\documentclass{article}

\PassOptionsToPackage{numbers, compress}{natbib}
\usepackage[preprint]{neurips_2026}

\usepackage[utf8]{inputenc}
\usepackage[T1]{fontenc}
\usepackage{hyperref}
\usepackage{url}
\usepackage{microtype}
\usepackage{graphicx}
\usepackage{booktabs}
\usepackage{caption}
\usepackage{subcaption}
\usepackage{amsmath}
\usepackage{amssymb}
\usepackage{mathtools}
\usepackage{bm}
\usepackage[capitalize,noabbrev]{cleveref}
\usepackage{colortbl}
\usepackage{multirow}
\usepackage{makecell}
\usepackage{siunitx}
\usepackage{wrapfig}
\usepackage{enumitem}
\usepackage{pifont}
\usepackage[most]{tcolorbox}
\usepackage{titlesec}
\usepackage{float}
\usepackage{placeins}
\usepackage{needspace}
\usepackage{array}
\newif\ifshowrev \showrevtrue
\newif\iffinalversion \finalversiontrue
\newcommand{\rev}[1]{\iffinalversion#1\else\ifshowrev{\color{red}\relax#1}\else#1\fi\fi}

\definecolor{best}{HTML}{B7CCEE}
\definecolor{grayrow}{gray}{0.95}
\definecolor{tabhead}{HTML}{F3F3F3}
\definecolor{oursrow}{HTML}{E6EEFB}
\definecolor{todored}{RGB}{200,30,30}
\definecolor{win}{HTML}{1F4E9C}
\definecolor{loss}{HTML}{C24E25}
\definecolor{accent}{HTML}{1F4E9C}
\definecolor{accentlight}{HTML}{EEF2FA}

\hypersetup{colorlinks=true,linkcolor=black,citecolor=black,urlcolor=black}
\titleformat{\section}{\normalfont\large\bfseries}{\thesection}{0.8em}{}
\titleformat{\subsection}{\normalfont\normalsize\bfseries}{\thesubsection}{0.8em}{}
\titlespacing*{\section}{0pt}{1.5ex plus 0.4ex minus 0.2ex}{0.8ex plus 0.2ex}
\titlespacing*{\subsection}{0pt}{1.2ex plus 0.3ex minus 0.2ex}{0.6ex plus 0.2ex}
\titlespacing*{\paragraph}{0pt}{0.9ex plus 0.3ex minus 0.2ex}{0.8em}

\newtcolorbox{highlights}{enhanced,colback=accentlight,colframe=accent,boxrule=0.6pt,arc=2pt,
  left=6pt,right=6pt,top=4pt,bottom=4pt,fonttitle=\bfseries\small,title={Highlights},
  coltitle=white,colbacktitle=accent,fontupper=\small}
\newenvironment{takeaway}{\par\smallskip\small}{\par\smallskip}
\newcommand{\takeawaytitle}[1]{\textbf{#1}\quad}

\newcommand{\model}{DiffuMamba-H-8B}
\newcommand{\modelmark}{DiffuMamba-H-8B}

\newcommand{\mask}{\texttt{[MASK]}}
\newcommand{\E}{\mathbb{E}}
\newcommand{\xz}{\mathbf{x}_0}
\newcommand{\xt}{\mathbf{x}_t}

\newcommand{\evalstep}{236{,}341}
\newcommand{\nParams}{8.79B}
\newcommand{\nParamsExact}{8{,}792{,}858{,}624}
\newcommand{\dModel}{4{,}096}
\newcommand{\nLayers}{32}
\newcommand{\nMamba}{26}
\newcommand{\nAttn}{6}
\newcommand{\attnLayers}{0, 6, 12, 18, 24, 30}
\newcommand{\nKV}{8}
\newcommand{\ropeTheta}{500{,}000}
\newcommand{\dMLP}{12{,}288}
\newcommand{\vocab}{126{,}464}
\newcommand{\seqLen}{8{,}192}
\newcommand{\blockSize}{32}
\newcommand{\nBlocks}{256}
\newcommand{\totalSteps}{236{,}341}
\newcommand{\totalTokens}{1.032T}
\newcommand{\totalTokensB}{1{,}031.8B}
\newcommand{\lladaTokens}{2.3T}
\newcommand{\tokenRatio}{2.2$\times$}
\newcommand{\decaySteps}{35{,}763}
\newcommand{\decayTokens}{154.7B}
\newcommand{\dWebRealTok}{236.5B}\newcommand{\dWebReal}{22.9\%}
\newcommand{\dWebSynTok}{258.8B}\newcommand{\dWebSyn}{25.1\%}
\newcommand{\dWeb}{48.0\%}
\newcommand{\dMathTok}{158.5B}\newcommand{\dMath}{15.4\%}
\newcommand{\dCodeTok}{144.8B}\newcommand{\dCode}{14.0\%}
\newcommand{\dStemTok}{142.2B}\newcommand{\dStem}{13.8\%}
\newcommand{\dKnowTok}{84.1B}\newcommand{\dKnow}{8.1\%}
\newcommand{\dReasTok}{6.9B}\newcommand{\dReas}{0.7\%}
\newcommand{\sCCvOne}{21.8\%}
\newcommand{\sCCvTwoReal}{1.1\%}
\newcommand{\sMathThree}{5.5\%}
\newcommand{\sMathMind}{5.7\%}
\newcommand{\sMathFour}{4.1\%}
\newcommand{\sCodeCC}{5.0\%}
\newcommand{\sCodeVtwo}{4.5\%}
\newcommand{\sCodeOpen}{3.3\%}
\newcommand{\sCodeSFT}{1.2\%}
\newcommand{\sRQA}{11.3\%}
\newcommand{\sSTEMSFT}{2.4\%}
\newcommand{\sDQA}{2.5\%}
\newcommand{\sFact}{2.4\%}
\newcommand{\sKnowSyn}{2.7\%}
\newcommand{\sWiki}{0.6\%}
\newcommand{\nemotronShare}{97\%}
\newcommand{\flopsPerTok}{141.46}
\newcommand{\totalFlops}{$1.46\times10^{23}$}
\newcommand{\flopRatio}{1.16$\times$}
\newcommand{\mfu}{22.8\%}
\newcommand{\tps}{204k}\newcommand{\tpsPerGPU}{1.60k}
\newcommand{\gpuHours}{$1.8\times10^{5}$}
\newcommand{\memMBfour}{59.3}
\newcommand{\valFinal}{1.3719}
\newcommand{\valPreDecay}{1.4207}
\newcommand{\oursARCC}{57.1}
\newcommand{\oursMMLU}{62.9}
\newcommand{\oursWG}{72.5}
\newcommand{\dlARCC}{+11.6}\newcommand{\dlMMLU}{$-$3.0}
\newcommand{\dlTQA}{+1.9}\newcommand{\dlWG}{$-$1.7}
\newcommand{\dlGSM}{+5.5}
\newcommand{\zMMLU}{62.7}
\newcommand{\lMMLU}{65.9}
\newcommand{\aARCC}{50.5}\newcommand{\aMMLU}{54.8}
\newcommand{\aWG}{67.2}
\newcommand{\bMMLU}{59.5}
\newcommand{\cMMLU}{61.6}
\newcommand{\mmluTwoHundred}{56.5}
\newcommand{\mmluStemA}{52.9}\newcommand{\mmluStemB}{58.1}\newcommand{\mmluStemC}{60.9}\newcommand{\mmluStemD}{61.6}\newcommand{\mmluStemE}{61.8}\newcommand{\mmluStemL}{63.4}
\newcommand{\mmluHumA}{49.4}\newcommand{\mmluHumB}{51.5}\newcommand{\mmluHumC}{53.2}\newcommand{\mmluHumD}{54.5}\newcommand{\mmluHumE}{54.8}\newcommand{\mmluHumL}{59.5}
\newcommand{\mmluSocA}{65.5}\newcommand{\mmluSocB}{69.2}\newcommand{\mmluSocC}{71.3}\newcommand{\mmluSocD}{72.0}\newcommand{\mmluSocE}{72.8}\newcommand{\mmluSocL}{74.8}
\newcommand{\mmluOthA}{62.0}\newcommand{\mmluOthB}{63.3}\newcommand{\mmluOthC}{65.4}\newcommand{\mmluOthD}{66.9}\newcommand{\mmluOthE}{66.4}\newcommand{\mmluOthL}{69.2}
\newcommand{\projMMLU}{60.5}
\newcommand{\nBursts}{10}
\newcommand{\maxSpike}{98{,}251}
\newcommand{\blOursMMLU}{62.9}
\newcommand{\blOursARCC}{57.1}
\newcommand{\blOursARCE}{79.2}
\newcommand{\blOursHS}{72.5}
\newcommand{\blOursTQA}{47.5}
\newcommand{\blOursWG}{72.5}
\newcommand{\blOursPIQA}{76.4}
\newcommand{\blOursHE}{31.7}
\newcommand{\blOursMBPP}{58.8}
\newcommand{\blOursMATHsub}{40.6}
\newcommand{\blOursBBHsub}{65.7}
\newcommand{\blLladaMMLU}{65.9}
\newcommand{\blLladaARCC}{45.5}
\newcommand{\blLladaARCE}{72.4}
\newcommand{\blLladaHS}{70.4}
\newcommand{\blLladaTQA}{45.6}
\newcommand{\blLladaWG}{74.3}
\newcommand{\blLladaPIQA}{73.8}
\newcommand{\blLladaGSM}{64.1}
\newcommand{\blLladaHE}{31.7}
\newcommand{\blLladaMBPP}{40.0}
\newcommand{\blLladaMATHsub}{26.8}
\newcommand{\blLladaBBHsub}{47.4}
\newcommand{\blLlamaThreeMMLU}{65.3}
\newcommand{\blLlamaThreeARCC}{53.1}
\newcommand{\blLlamaThreeARCE}{77.9}
\newcommand{\blLlamaThreeHS}{79.1}
\newcommand{\blLlamaThreeTQA}{44.0}
\newcommand{\blLlamaThreeWG}{77.0}
\newcommand{\blLlamaThreePIQA}{79.5}
\newcommand{\blLlamaThreeMBPP}{49.2}
\newcommand{\blLlamaThreeMATHsub}{15.3}
\newcommand{\blLlamaThreeBBHsub}{60.5}
\newcommand{\blLlamaTwoMMLU}{45.7}
\newcommand{\blLlamaTwoARCC}{46.2}
\newcommand{\blLlamaTwoARCE}{74.5}
\newcommand{\blLlamaTwoHS}{76.0}
\newcommand{\blLlamaTwoTQA}{38.9}
\newcommand{\blLlamaTwoWG}{73.6}
\newcommand{\blLlamaTwoPIQA}{77.6}
\newcommand{\blLlamaTwoHE}{0.0}
\newcommand{\blLlamaTwoMBPP}{22.8}
\newcommand{\blLlamaTwoMATHsub}{4.6}
\newcommand{\blLlamaTwoBBHsub}{38.0}
\newcommand{\blQwenMMLU}{74.2}
\newcommand{\blQwenARCC}{51.4}
\newcommand{\blQwenARCE}{77.4}
\newcommand{\blQwenHS}{79.0}
\newcommand{\blQwenTQA}{56.3}
\newcommand{\blQwenWG}{76.4}
\newcommand{\blQwenPIQA}{78.7}
\newcommand{\blQwenMBPP}{62.8}
\newcommand{\blQwenMATHsub}{41.7}
\newcommand{\blQwenBBHsub}{63.6}
\newcommand{\blMistralMMLU}{62.5}
\newcommand{\blMistralARCC}{53.9}
\newcommand{\blMistralARCE}{79.5}
\newcommand{\blMistralHS}{81.1}
\newcommand{\blMistralTQA}{42.6}
\newcommand{\blMistralWG}{77.4}
\newcommand{\blMistralPIQA}{80.7}
\newcommand{\blMistralHE}{0.6}
\newcommand{\blMistralMBPP}{38.4}
\newcommand{\blMistralMATHsub}{12.5}
\newcommand{\blMistralBBHsub}{53.2}
\newcommand{\blDreamMMLU}{71.5}
\newcommand{\blDreamARCC}{59.3}
\newcommand{\blDreamARCE}{83.9}
\newcommand{\blDreamHS}{73.5}
\newcommand{\blDreamTQA}{43.7}
\newcommand{\blDreamWG}{72.5}
\newcommand{\blDreamPIQA}{74.3}
\newcommand{\blDreamHE}{15.9}
\newcommand{\blDreamMBPP}{56.8}
\newcommand{\blDreamMATHsub}{34.0}
\newcommand{\blDreamBBHsub}{63.6}
\newcommand{\blIlladaMMLU}{74.8}
\newcommand{\blIlladaARCC}{59.0}
\newcommand{\blIlladaARCE}{83.1}
\newcommand{\blIlladaHS}{74.1}
\newcommand{\blIlladaTQA}{44.1}
\newcommand{\blIlladaWG}{78.1}
\newcommand{\blIlladaPIQA}{75.8}
\newcommand{\blIlladaMBPP}{56.8}
\newcommand{\blIlladaMATHsub}{28.6}
\newcommand{\blIlladaBBHsub}{72.6}
\newcommand{\blNemoMMLU}{76.0}
\newcommand{\blNemoARCC}{59.4}
\newcommand{\blNemoARCE}{82.2}
\newcommand{\blNemoHS}{71.8}
\newcommand{\blNemoTQA}{46.2}
\newcommand{\blNemoWG}{74.0}
\newcommand{\blNemoPIQA}{74.1}
\newcommand{\blNemoHE}{47.6}
\newcommand{\blNemoMBPP}{66.4}
\newcommand{\blNemoMATHsub}{65.8}
\newcommand{\blNemoBBHsub}{79.8}
\newcommand{\blEdlmMMLU}{76.0}
\newcommand{\blEdlmARCC}{60.4}
\newcommand{\blEdlmARCE}{81.4}
\newcommand{\blEdlmHS}{74.3}
\newcommand{\blEdlmTQA}{51.3}
\newcommand{\blEdlmWG}{76.1}
\newcommand{\blEdlmPIQA}{76.1}
\newcommand{\blEdlmHE}{31.1}
\newcommand{\blEdlmMBPP}{62.8}
\newcommand{\blEdlmMATHsub}{43.1}
\newcommand{\blEdlmBBHsub}{71.3}
\newcommand{\blSumiMMLU}{54.7}
\newcommand{\blSumiARCC}{39.7}
\newcommand{\blSumiARCE}{68.3}
\newcommand{\blSumiHS}{52.7}
\newcommand{\blSumiWG}{63.3}
\newcommand{\blSumiPIQA}{67.3}
\newcommand{\blSumiHE}{22.0}
\newcommand{\blSumiMBPP}{26.2}
\newcommand{\blSumiMATHsub}{8.7}
\newcommand{\blOursGSMstrict}{75.8}
\newcommand{\blLladaGSMstrict}{70.4}
\newcommand{\blLlamaThreeGSMstrict}{47.6}
\newcommand{\blLlamaTwoGSMstrict}{12.9}
\newcommand{\blQwenGSMstrict}{83.9}
\newcommand{\blMistralGSMstrict}{36.8}
\newcommand{\blDreamGSMstrict}{75.1}
\newcommand{\blIlladaGSMstrict}{79.5}
\newcommand{\blNemoGSMstrict}{87.0}
\newcommand{\blEdlmGSMstrict}{85.6}
\newcommand{\blSumiGSMstrict}{32.5}
\newcommand{\blOursHEfence}{65.9}
\newcommand{\blLladaHEfence}{31.7}
\newcommand{\blLlamaThreeHEfence}{34.8}
\newcommand{\blLlamaTwoHEfence}{15.2}
\newcommand{\blQwenHEfence}{55.5}
\newcommand{\blMistralHEfence}{27.4}
\newcommand{\blDreamHEfence}{44.5}
\newcommand{\blIlladaHEfence}{46.3}
\newcommand{\blNemoHEfence}{68.3}
\newcommand{\blEdlmHEfence}{65.2}
\newcommand{\blSumiHEfence}{26.2}
\newcommand{\blOursAvgPlace}{64.6}
\newcommand{\blLladaAvgPlace}{55.3}
\newcommand{\blLlamaThreeAvgPlace}{56.9}
\newcommand{\blLlamaTwoAvgPlace}{43.8}
\newcommand{\blQwenAvgPlace}{66.7}
\newcommand{\blMistralAvgPlace}{53.9}
\newcommand{\blDreamAvgPlace}{62.7}
\newcommand{\blIlladaAvgPlace}{64.4}
\newcommand{\blNemoAvgPlace}{70.9}
\newcommand{\blEdlmAvgPlace}{68.6}
\newcommand{\blSumiAvgPlace}{43.2}
\newcommand{\blLladaFlopsActual}{$1.25\times10^{23}$}
\newcommand{\blpLladaBBH}{49.7}\newcommand{\blpLladaGSM}{70.3}\newcommand{\blpLladaMATH}{31.4}\newcommand{\blpLladaHE}{35.4}
\newcommand{\blpIlladaMATH}{38.4}
\newcommand{\blpSumiBBH}{31.8}\newcommand{\blpSumiTQA}{46.6}
\newcommand{\blMatchOursFlops}{$1.04\times10^{23}$}\newcommand{\blMatchLladaFlops}{$1.08\times10^{23}$}
\newcommand{\blMatchOursMMLU}{54.8}\newcommand{\blMatchOursARCC}{50.5}\newcommand{\blMatchOursPIQA}{75.8}\newcommand{\blMatchOursHE}{50.6}
\newcommand{\blMatchLladaMMLU}{58.5}\newcommand{\blMatchLladaARCC}{50.7}\newcommand{\blMatchLladaPIQA}{75.4}\newcommand{\blMatchLladaHE}{19.5}
\newcommand{\blVizBPasses}{60}\newcommand{\blVizBPassesThr}{24}
\newcommand{\lcGsmDmOneAcc}{\rev{75.8}}\newcommand{\lcGsmDmOneTps}{\rev{69.3}}\newcommand{\lcGsmDmOneSpd}{\rev{4.8}}
\newcommand{\lcGsmDmTnfTps}{\rev{115.4}}\newcommand{\lcGsmDmTnfSpd}{\rev{7.9}}\newcommand{\lcGsmDmTnfTpf}{\rev{1.72}}
\newcommand{\lcGsmDmTnAcc}{\rev{75.4}}\newcommand{\lcGsmDmTnTps}{\rev{129.6}}\newcommand{\lcGsmDmTnSpd}{\rev{8.9}}\newcommand{\lcGsmDmTnTpf}{\rev{1.98}}
\newcommand{\lcGsmDmTeTps}{\rev{152.0}}\newcommand{\lcGsmDmTeSpd}{\rev{10.4}}\newcommand{\lcGsmDmTeTpf}{\rev{2.38}}
\newcommand{\lcGsmDmTsAcc}{\rev{74.7}}\newcommand{\lcGsmDmTsTps}{\rev{171.8}}\newcommand{\lcGsmDmTsSpd}{\rev{11.8}}\newcommand{\lcGsmDmTsTpf}{\rev{2.69}}
\newcommand{\lcGsmDmTfTps}{\rev{234.1}}\newcommand{\lcGsmDmTfSpd}{\rev{16.1}}\newcommand{\lcGsmDmTfTpf}{\rev{3.75}}
\newcommand{\lcGsmDmKtwoAcc}{\rev{67.7}}\newcommand{\lcGsmDmKtwoTps}{\rev{126.8}}\newcommand{\lcGsmDmKtwoSpd}{\rev{8.7}}\newcommand{\lcGsmDmKtwoTpf}{\rev{1.89}}
\newcommand{\lcGsmDmKfourAcc}{\rev{47.1}}\newcommand{\lcGsmDmKfourTps}{\rev{240.7}}\newcommand{\lcGsmDmKfourSpd}{\rev{16.5}}\newcommand{\lcGsmDmKfourTpf}{\rev{3.74}}
\newcommand{\lcGsmDmKeightTps}{\rev{451.4}}\newcommand{\lcGsmDmKeightSpd}{\rev{31.0}}\newcommand{\lcGsmDmKeightTpf}{\rev{7.73}}
\newcommand{\lcGsmLlAcc}{\rev{70.1}}\newcommand{\lcGsmLlTps}{\rev{14.6}}
\newcommand{\lcGsmFdParAcc}{\rev{68.5}}\newcommand{\lcGsmFdParTps}{\rev{51.6}}\newcommand{\lcGsmFdParSpd}{\rev{3.5}}
\newcommand{\lcGsmQwAcc}{\rev{83.9}}\newcommand{\lcGsmQwTps}{\rev{111.6}}\newcommand{\lcGsmQwSpd}{\rev{7.7}}
\newcommand{\lcGsmLmAcc}{\rev{47.6}}\newcommand{\lcGsmLmTps}{\rev{100.4}}\newcommand{\lcGsmLmSpd}{\rev{6.9}}
\newcommand{\lcGsmDmOverLlPar}{\rev{4.8}}
\newcommand{\lcGsmDmOverFdPar}{\rev{2.5}}
\newcommand{\lcGsmLlParAcc}{\rev{70.1}}\newcommand{\lcGsmLlParTps}{\rev{27.1}}\newcommand{\lcGsmLlParSpd}{\rev{1.9}}
\newcommand{\lcGsmDmTsOverFdPar}{\rev{3.3}}
\newcommand{\lcGsmDmKtwoDrop}{\rev{8.1}}

\newcommand{\lgDmOne}{\rev{77.9}}\newcommand{\lgDmTwo}{\rev{77.8}}
\newcommand{\lgDmFour}{\rev{77.7}}\newcommand{\lgDmEight}{\rev{77.5}}
\newcommand{\lgDmSixteen}{\rev{77.0}}\newcommand{\lgDmTt}{\rev{75.9}}
\newcommand{\lgDmSf}{\rev{74.0}}\newcommand{\lgDmOte}{\rev{72.1}}\newcommand{\lgMemDmOte}{\rev{20}}
\newcommand{\lgQwOne}{115.6}
\newcommand{\lgQwFour}{115.2}
\newcommand{\lgQwSixteen}{109.9}\newcommand{\lgQwTt}{103.2}
\newcommand{\lgQwSf}{91.7}\newcommand{\lgQwOte}{74.6}
\newcommand{\lgMemQwOte}{24}\newcommand{\lgLmOne}{108.5}
\newcommand{\lgLmFour}{108.0}
\newcommand{\lgLmSixteen}{101.5}
\newcommand{\lgLmTt}{93.4}\newcommand{\lgLmSf}{81.6}
\newcommand{\lgLmOte}{64.2}\newcommand{\lgMemLmOte}{34}
\newcommand{\lgFdOne}{62.8}
\newcommand{\lgFdFour}{35.0}
\newcommand{\lgFdSixteen}{8.8}\newcommand{\lgFdTt}{OOM}
\newcommand{\lgFdSf}{OOM}\newcommand{\lgFdOte}{OOM}
\newcommand{\lgLlOne}{24.3}
\newcommand{\lgLlFour}{6.1}
\newcommand{\lgLlSixteen}{t/o}\newcommand{\lgLlTt}{t/o}
\newcommand{\lgLlSf}{t/o}\newcommand{\lgLlOte}{t/o}
\newcommand{\lgQwOverDmOne}{\rev{1.5}}
\newcommand{\lgMemBwDmOte}{\rev{3.8}}\newcommand{\lgMemBwQwOverDm}{\rev{2.5}}\newcommand{\lgMemBwLmOverDm}{\rev{4.9}}
\newcommand{\lgDmKtwoOne}{\rev{152.2}}\newcommand{\lgDmKtwoFour}{\rev{151.8}}
\newcommand{\lgDmKtwoSixteen}{\rev{150.3}}\newcommand{\lgDmKtwoTt}{\rev{148.1}}\newcommand{\lgDmKtwoSf}{\rev{147.0}}\newcommand{\lgDmKtwoOte}{\rev{141.9}}
\newcommand{\lgDmKfourOne}{\rev{289.0}}\newcommand{\lgDmKfourFour}{\rev{288.2}}
\newcommand{\lgDmKfourSixteen}{\rev{285.3}}\newcommand{\lgDmKfourTt}{\rev{281.3}}\newcommand{\lgDmKfourSf}{\rev{273.7}}\newcommand{\lgDmKfourOte}{\rev{266.0}}
\newcommand{\gainBBH}{+18.3}
\newcommand{\gainMATH}{+13.7}
\newcommand{\gainMBPP}{+18.8}
\newcommand{\inOursMMLU}{64.7}   \newcommand{\inLladaMMLU}{64.6}
\newcommand{\inOursMMLUPro}{50.5} \newcommand{\inLladaMMLUPro}{38.8}
\newcommand{\inOursARCC}{85.8}   \newcommand{\inLladaARCC}{87.7}
\newcommand{\inOursGSM}{89.7}    \newcommand{\inLladaGSM}{82.2}
\newcommand{\inOursMATH}{55.0}   \newcommand{\inLladaMATH}{38.6}
\newcommand{\inOursHE}{73.2}     \newcommand{\inLladaHE}{44.5}
\newcommand{\inOursMBPP}{52.2}   \newcommand{\inLladaMBPP}{42.4}
\newcommand{\inOursIFEval}{65.1} \newcommand{\inLladaIFEval}{55.5}
\newcommand{\inOursAvg}{67.0}    \newcommand{\inLladaAvg}{56.8}
\newcommand{\inIlMMLU}{\rev{71.5}}  \newcommand{\inIlMMLUPro}{\rev{50.3}} \newcommand{\inIlARCC}{\rev{86.3}}
\newcommand{\inIlGSM}{\rev{88.3}}     \newcommand{\inIlMATH}{\rev{52.8}}   \newcommand{\inIlHE}{\rev{61.6}}
\newcommand{\inIlMBPP}{\rev{54.4}}  \newcommand{\inIlIFEval}{\rev{57.3}} \newcommand{\inIlAvg}{\rev{65.3}}
\newcommand{\inIlMTB}{\rev{7.68}}\newcommand{\inIlAvgRep}{\rev{66.4}}\newcommand{\inIlMTBzero}{\rev{7.34}}
\newcommand{\inSFTSamples}{1.93M}
\newcommand{\inSFTTokens}{1.54B}
\newcommand{\inOursMTB}{7.61} \newcommand{\inLladaMTB}{6.98}
\newcommand{\inOursMTBtwo}{7.28} \newcommand{\inLladaMTBtwo}{6.38}
\newcommand{\pdMMLU}{$-$3.0}\newcommand{\pseMMLU}{0.4}\newcommand{\pzMMLU}{$-$7.0}\newcommand{\pnMMLU}{14{,}042}
\newcommand{\pdARCC}{+11.6}\newcommand{\pseARCC}{1.3}\newcommand{\pzARCC}{9.1}\newcommand{\pnARCC}{1{,}172}
\newcommand{\pdARCE}{+6.8}\newcommand{\pseARCE}{0.8}\newcommand{\pzARCE}{8.3}\newcommand{\pnARCE}{2{,}376}
\newcommand{\pdHS}{+2.1}\newcommand{\pseHS}{0.3}\newcommand{\pzHS}{6.5}\newcommand{\pnHS}{10{,}042}
\newcommand{\pdWG}{$-$1.7}\newcommand{\pseWG}{1.4}\newcommand{\pzWG}{$-$1.3}\newcommand{\pnWG}{1{,}267}
\newcommand{\pdPIQA}{+2.6}\newcommand{\psePIQA}{0.8}\newcommand{\pzPIQA}{3.2}\newcommand{\pnPIQA}{1{,}838}
\newcommand{\pdTQA}{+1.9}\newcommand{\pseTQA}{0.9}\newcommand{\pzTQA}{2.0}\newcommand{\pnTQA}{817}
\newcommand{\pdGSM}{+5.5}\newcommand{\pseGSM}{1.4}\newcommand{\pzGSM}{3.9}\newcommand{\pnGSM}{1{,}319}
\newcommand{\pdMATH}{+13.7}\newcommand{\pseMATH}{2.1}\newcommand{\pzMATH}{6.4}\newcommand{\pnMATH}{503}
\newcommand{\pdBBH}{+18.3}\newcommand{\pseBBH}{1.8}\newcommand{\pzBBH}{10.3}\newcommand{\pnBBH}{1{,}080}
\newcommand{\pdHE}{+34.1}\newcommand{\pseHE}{3.9}\newcommand{\pzHE}{8.7}\newcommand{\pnHE}{164}
\newcommand{\pdMBPP}{+18.8}\newcommand{\pseMBPP}{2.2}\newcommand{\pzMBPP}{8.7}\newcommand{\pnMBPP}{500}
\newcommand{\lgDmKeep}{\rev{93\%}}\newcommand{\lgQwKeep}{65\%}
\newcommand{\kvVsLlada}{21$\times$}\newcommand{\kvVsLlama}{5.3$\times$}\newcommand{\kvVsQwen}{2.3$\times$}

\makeatletter\renewcommand{\@noticestring}{\noindent\rule{0.4\columnwidth}{0.4pt}\par\vspace{1pt}\hspace*{1.8em}$^{*}$Correspondence: \href{mailto:vaibhav.singh@mila.quebec}{\texttt{vaibhav.singh@mila.quebec}}\par\hspace*{1.8em}$^{\dagger}$Work done while at ServiceNow Research.\par\hspace*{1.8em}Preprint. Under review.}\makeatother

\hypersetup{pdftitle={DiffuMamba-H-8B: Efficient Diffusion Language Modeling with a Hybrid State-Space Backbone},
  pdfauthor={Vaibhav Singh, Pierre-Andre Noel, Torsten Scholak, Eugene Belilovsky, Oleksiy Ostapenko}}

\definecolor{abstractbg}{HTML}{F2F2F2}
\newtcolorbox{abstractbox}{enhanced,colback=abstractbg,colframe=abstractbg,boxrule=0pt,arc=6pt,
  left=14pt,right=14pt,top=8pt,bottom=9pt,before skip=6pt,after skip=12pt}

\title{\modelmark:\\Efficient Diffusion Language Modeling\\with a Hybrid State-Space Backbone}

\author{%
  \textbf{Vaibhav~Singh}$^{1,2*}$ \quad \textbf{Pierre-Andr\'e~No\"el}$^{3}$ \quad \textbf{Torsten~Scholak}$^{4\dagger}$\\
  \textbf{Eugene~Belilovsky}$^{1,2}$ \quad \textbf{Oleksiy~Ostapenko}$^{5\dagger}$\\[4pt]
  $^{1}$Mila \quad $^{2}$Concordia University \quad $^{3}$ServiceNow Research  \quad $^{4}$Cohere \quad $^{5}$LawZero
}

\begin{document}

\maketitle

\begin{abstract}
Masked diffusion language models (MDLMs) can generate many tokens in parallel yet their decoding throughout is still limited. Vanilla MDLMs denoise the whole sequence at every step preclusing the use of exact KV-cache. Block diffusion language models (BDLMs) enable exact caching but with full attention cache memory grows linearly with sequence length, thus limiting throughput. We present \model{}, a hybrid BDLM trained from scratch that combines state-space and attention layers to address both limitations without sacrificing quality. Most layers maintain a fixed-size recurrent state, and the training objective supervises all blocks in a single forward pass. Under a common evaluation protocol, \model{} outperforms LLaDA-8B-Base on most benchmarks using fewer than half as many training tokens. After supervised fine-tuning, it surpasses LLaDA-8B-Instruct on all instruction-following, math, and code benchmarks. As generation length increases, \model{} sustains high throughput, while full-attention diffusion models experience substantial slowdowns or run out of memory. With confidence-based parallel decoding \rev{at the same confidence threshold it answers GSM8K \lcGsmDmOverLlPar$\times$ faster than LLaDA-8B and \lcGsmDmOverFdPar$\times$ faster than LLaDA with the Fast-dLLM cache, while being more accurate than both}. These results show that
hybrid block diffusion is a practical path to fast, exact-cache diffusion language models.

\end{abstract}

\begin{figure}[!b]
  \centering
  \includegraphics[scale=1]{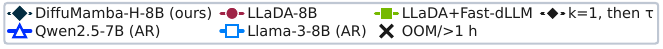}\\[1pt]
  \captionsetup[sub]{skip=1pt}
  \subcaptionbox{Accuracy vs.\ throughput\label{fig:headline:a}}[0.5\linewidth]{\includegraphics[width=\linewidth]{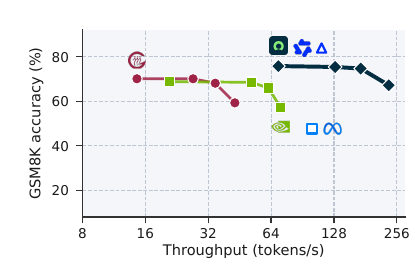}}%
  \subcaptionbox{Memory vs.\ generated tokens\label{fig:headline:b}}[0.5\linewidth]{\includegraphics[width=\linewidth]{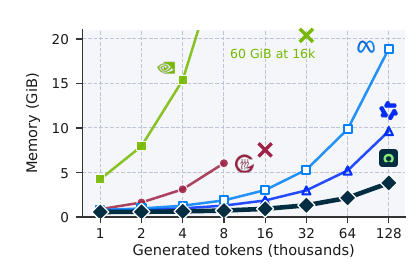}}
  \caption{\rev{\textbf{\model{} decodes faster, more accurately and with less memory than diffusion baselines}
  (batch 1, one H100, bf16; settings in \cref{tab:throughput}). (a) GSM8K accuracy against throughput, one token per step
  and then confidence thresholds $\tau=0.9, 0.7, 0.5$: at $\tau=0.9$, \model{} answers at \lcGsmDmTnTps{} tokens/s with
  \lcGsmDmTnAcc\% accuracy, \lcGsmDmOverLlPar$\times$ faster than LLaDA and \lcGsmDmOverFdPar$\times$ faster than
  LLaDA + Fast-dLLM at the same threshold, and more accurate than both (Qwen2.5, trained on 18T tokens, for reference).
  (b) GPU memory beyond the weights while generating ($\times$: out of memory or over one hour): at 128k tokens
  \model{} needs \lgMemBwDmOte~GiB, \lgMemBwQwOverDm$\times$ less than Qwen2.5 and \lgMemBwLmOverDm$\times$ less than
  Llama-3, while LLaDA times out beyond 8k and LLaDA + Fast-dLLM runs out of memory at 32k.}}
  \label{fig:headline}
\end{figure}

\section{Introduction}
\label{sec:intro}

Diffusion language models have recently become a competitive alternative to autoregressive (AR) generation.
Masked diffusion language models (MDLMs) replace left-to-right next-token prediction with iterative denoising: a
sequence is corrupted by replacing tokens with a \mask{} symbol, and a bidirectional network learns to recover
it~\citep{austin2021d3pm,lou2024sedd,sahoo2024mdlm,shi2024md4}. Each denoising pass can commit several tokens at
once, and every position is conditioned on context from both sides. Recently these MDLMs, when trained from scratch offer very competitive perforamnce with AR models of same size e.g. LLaDA-8B~\citep{nie2025llada}. Such competitive performance is similarly observed in adapting \rev{pretrained} AR checkpoints\rev{, which inherit their pretraining compute,}, for e.g. Dream~\citep{ye2025dream}, LLaDA-100B~\citep{bie2025llada2}. Other open diffusion models span a range of scales, from 3B to 25B parameters~\citep{nemotron2026labsdiffusion,diffusiongemma2026}. Commercial diffusion models~\citep{song2025seeddiffusion,google2025geminidiffusion} report substantially higher generation throughput with Mercury Coder Mini achieving over $5\times$ the throughput of Gemini 2.0 Flash-Lite in independent API benchmarks~\citep{inception2025mercury}.
For open MDLMs, however, much of the reported speed-up rests on \rev{approximate caching}. A vanilla MDLM denoises the full sequence: every
step runs the network over the prompt and over all response positions, including masked positions that will only be
decided many steps later, so nothing computed in one step can be reused exactly in the next. Fast implementations
therefore add training-free caches~\citep{wu2026fastdllm,ma2025dkv} that reuse stale activations the model was never
trained to reuse, trading exactness for speed.

Block diffusion~\citep{arriola2025bd3lm}
generates fixed-size blocks left to
right while acting as a standard bi-directional MDLM within the current block and as a standard AR model accross the blocks allowing for exact block caching. With full attention, however, the cache grows linearly with the context, and so do memory and
latency. State-space models such as Mamba-2~\citep{gu2024mamba,dao2024mamba2}
keep a fixed-size state instead: hybrids with a few attention layers match Transformers in AR language modeling~\citep{lieber2024jamba,waleffe2024empirical,de2024griffin}, bidirectional Mamba denoisers match attention
denoisers at up to 1.3B parameters~\citep{singh2026diffumamba}, and they can be cached exactly with a block-restricted reverse scan~\citep{chaturvedi2026partial}. A hybrid block-diffusion model thus enables exact caching
at a per-step cost that grows only modestly with context length.
To our knowledge, no such model has been trained from scratch
at scales relevant to real-world deployment. Moreover, even leading open-weight MDLMs at the 8B scale, such as iLLaDA~\citep{illada2026}, do not disclose their training data composition, limiting their utility for open research.

We present \model{}, a hybrid block-diffusion language model that interleaves \nMamba{}
bidirectional Mamba-2 layers with \nAttn{} grouped-query attention layers. Block diffusion makes every cached
computation exact, and the Mamba-2 layers keep the cache small: during generation only \nAttn{} of the \nLayers{}
layers store keys and values, while the others carry a fixed-size state. Under an identical evaluation protocol,
\model{} improves over LLaDA-8B-Base by \gainBBH{} points on BBH, \rev{\gainMATH}{} on MATH, \gainMBPP{} on MBPP,
\dlARCC{} on ARC-Challenge and \rev{\dlGSM{}} on GSM8K, and scores higher on ten of the twelve benchmarks of
\cref{tab:placement}; LLaDA-8B-Base remains ahead on MMLU (\dlMMLU)\rev{, and WinoGrande (\dlWG) is within noise}.

We train \model{} with an all-blocks, \rev{three-stream} objective (\cref{sec:model,sec:objective}), in which a clean causal stream and two complementary
noisy copies of each sequence share one forward pass, so that every token of every block is supervised.
We train on 1.03T tokens from publicly available datasets
(\cref{sec:data}) and maintain training stability despite
recurring gradient-norm spikes using a spike guard and
verified rollbacks (\cref{sec:training,sec:stability}). We compare \model{} with LLaDA-8B-Base and with AR models of
similar size under a single evaluation protocol (\cref{sec:evaluation}), follow every benchmark
through training, where the learning-rate decay raised MMLU from \mmluTwoHundred{} to \oursMMLU{}
(\cref{app:analysis}), and measure decoding speed and memory against LLaDA (\cref{sec:throughput}, \cref{fig:headline}).

\section{Related Work}
\label{sec:related}

\paragraph{Masked diffusion language models.}
Discrete diffusion corrupts tokens with a forward Markov process and learns its
reversal~\citep{austin2021d3pm,campbell2022ctmc}. The absorbing-state, or \emph{masked}, instance \rev{is currently
the most widely used for text, although uniform-state~\citep{sahoo2025duo,sumi2026} and continuous~\citep{gulrajani2023plaid,dieleman2022cdcd} diffusion have seen renewed interest}. \rev{MDLM~\citep{sahoo2024mdlm}, MD4~\citep{shi2024md4} and RADD~\citep{ou2025radd}}
show that it reduces to a weighted masked cross-entropy that bounds the data log-likelihood.
LLaDA~\citep{nie2025llada} scaled this recipe to 8B parameters and reached parity with AR models of similar
size, and iLLaDA~\citep{illada2026} improves it\rev{ by scaling it to 12T tokens with grouped-query attention and an 8k context,} also from scratch. Most other large MDLMs start from AR
weights~\citep{ye2025dream,gong2025diffucoder,bie2025llada2,efficientdlm2025}, and
Nemotron-Labs-Diffusion~\citep{nemotron2026labsdiffusion} trains a joint AR--diffusion objective.
Sumi~\citep{sumi2026} trains a uniform-state model from scratch.
Like LLaDA, \model{} is trained from scratch, so our like-for-like reference is LLaDA-8B-Base;
\cref{tab:placement} evaluates the others in the same harness.

\paragraph{Block diffusion and caching.}
Block diffusion~\citep{arriola2025bd3lm} interpolates between AR and diffusion decoding: blocks are generated left to
right and denoised internally, and a block-causal objective with a clean and a noisy stream makes the cache of
finished blocks exact. Most block-diffusion LLMs adapt AR models to this
form~\citep{cheng2025sdar,wu2025fastdllmv2,tian2025nbdiff}, some by changing the block size during
training~\citep{bie2025llada2,wang2025tracerl}. Other work denoises several blocks at once~\citep{wang2025d2f,jin2026multiblock}, varies the block size~\citep{lu2025adablock,jain2026abd},
or caches an any-order model with causal attention~\citep{sahoo2025esoteric}. For full-sequence MDLMs, training-free caches
reuse keys and values across denoising steps and refresh them selectively, which approximates the
bidirectional computation~\citep{wu2026fastdllm,ma2025dkv,liu2025dllmcache,hu2025flashdlm,nguyentri2025elasticcache,
jiang2025d2cache,song2025sparsedllm,wu2026dynamicdllm,nguyentri2026flashdllm}. A second line cuts the number of steps through confidence-aware parallel
decoding~\citep{wu2026fastdllm}, self-speculative or draft-and-verify decoding~\citep{gao2025ssd,wu2025freedave}
and left-to-right samplers for block models~\citep{hou2026pard}; a third serves cached decoding at
scale~\citep{kedia2026sangam,zhu2026blockserve}. \model{} instead gets an exact cache from training. Its objective \rev{extends} the clean/noisy two-stream construction of block diffusion \rev{to} all blocks at
once, \rev{with a second, complementary noisy copy (as in the complementary masks of Fast-dLLM v2 and LLaDA2.0), giving three streams,} and is implemented for recurrent layers.

\paragraph{State-space models and hybrids.}
Selective state-space models~\citep{gu2024mamba,dao2024mamba2,lahoti2026mamba3} and gated linear
attention~\rev{\citep{yang2024gla,yang2024gdn}} carry a fixed-size state and match attention in AR language modeling at scale.
Hybrids that keep a minority of attention layers \rev{to} recover the in-context recall that pure \rev{recurrent (SSM or linear-attention) models}
lack~\citep{lieber2024jamba,waleffe2024empirical,de2024griffin,glorioso2024zamba,ren2024samba,dong2024hymba}
now underlie many large AR models~\citep{nvidia2025nemotronh,nvidia2025nano2,nvidia2025nemotron3,nvidia2026nemotron3super,nvidia2026nemotron3ultra,zuo2025falconh1,minimax2025minimax01,kimi2025kimilinear}.
For diffusion, DiffuMamba~\citep{singh2026diffumamba} shows that bidirectional Mamba denoisers and
Mamba--attention hybrids match attention denoisers up to 1.3B parameters with much higher inference throughput.
\citet{chaturvedi2026partial} restrict the reverse scan to the active block so that small hybrids can be cached
exactly, and \citet{singh2026fixedstate} train 3B attention, Mamba and hybrid block-diffusion models and show
that only the state-space cache keeps memory and per-step latency constant in context length. Other work starts
from pretrained checkpoints: FLARE~\citep{flare2026} and
dQwen3.5~\citep{dqwen2026} convert AR attention--recurrent hybrids, LLaDA-Hybrid~\citep{kim2026retrofitting}
linearizes prefix attention in some layers of a diffusion model, and TwoTower~\citep{reda2026twotower}
pairs a frozen hybrid AR context model with a diffusion denoiser. \model{} keeps the DiffuMamba layout, with
attention every sixth layer, and trains it from scratch at 8B parameters with an exact block cache\rev{ while restricting the reverse scan to the active block~\citep{chaturvedi2026partial}}.

\section{The DiffuMamba Training Paradigm}
\label{sec:paradigm}

We train \model{} from random initialization on 1.03T tokens
from publicly available datasets (\cref{sec:data}), using a
hybrid architecture (\cref{sec:model}), an all-blocks,
\rev{three-stream} block-diffusion objective (\cref{sec:objective}),
and a warmup--stable--decay optimization schedule
(\cref{sec:training}).

\subsection{Architecture}
\label{sec:model}

\begin{figure}[t]
  \centering
  \input{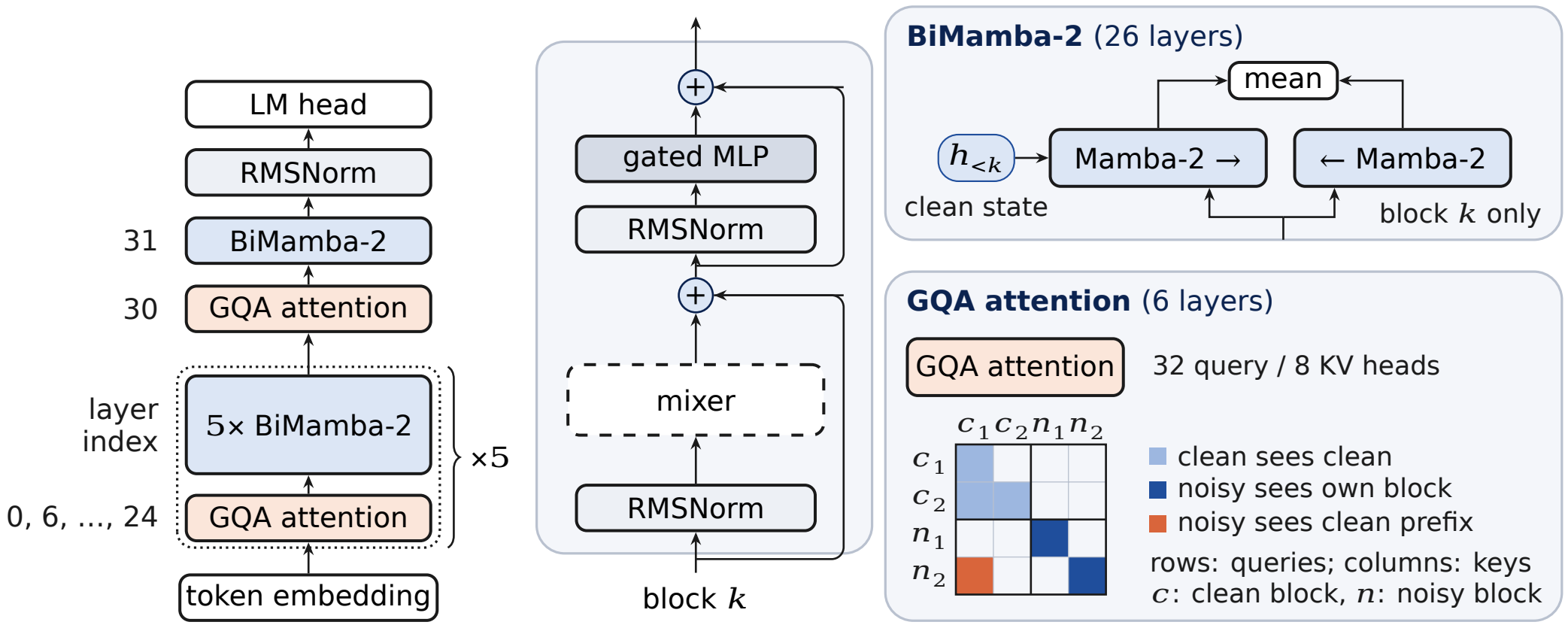}
  \caption{\textbf{Architecture of \model.} \textbf{(a)} \nAttn{} grouped-query attention layers (\attnLayers) among
  \nMamba{} bidirectional Mamba-2 \cite{dao2024mamba2} layers. \textbf{(b)} Every layer is a pre-norm residual block whose mixer is either
  bidirectional Mamba-2  or attention. \textbf{(c)} On noisy block $k$, the forward Mamba-2 scan continues from the clean prefix's
  state $h_{<k}$ and the reverse scan stays inside the block; attention uses the block-causal mask\rev{~\citep{arriola2025bd3lm}}, shown here for two
  clean blocks $c_1, c_2$ and two noisy blocks $n_1, n_2$. Only 6 of the 32 layers keep a growing key--value cache; the other 26 carry a fixed-size state, which keeps the decoding state small.}
  \label{fig:architecture}
\end{figure}

\paragraph{Backbone.}
\model{} follows the LLaDA-8B-Base configuration~\citep{nie2025llada} in width, depth, MLP and vocabulary, and
replaces most of its attention layers with state-space layers (\cref{fig:architecture}; \cref{app:spec} compares the specification with LLaDA and iLLaDA). The network
has \nLayers{} pre-norm residual layers of width \dModel{}. Six of them, layers \attnLayers{}, keep
attention. Following DiffuMamba~\citep{singh2026diffumamba}, we place one attention layer at the
input and one after every five recurrent layers. These layers use grouped-query
attention~\citep{ainslie2023gqa} with \nKV{} key--value heads and rotary position
embeddings~\citep{su2024roformer} with base \ropeTheta. The remaining \nMamba{} layers are bidirectional
Mamba-2~\citep{dao2024mamba2}: a forward and a reverse selective scan whose outputs are combined. Every layer
has a gated MLP of width \dMLP{}. The model has \nParamsExact{} parameters (\nParams), which follow directly
from the layer shapes (\cref{app:params}): \nAttn{} attention layers of 192.9M parameters, \nMamba{} BiMamba-2
layers of 253.8M, and untied input and output embeddings of 518.0M each; 7.76B parameters are not embeddings. We use the LLaDA
tokenizer with a vocabulary of \vocab{} entries, including the \mask{} token, a context of \seqLen{} tokens and
a block size of \blockSize{}, so each training sequence has \nBlocks{} blocks.

\paragraph{Block-causal visibility.}
The model is a block-diffusion denoiser~\citep{arriola2025bd3lm}. A sequence is split into
\nBlocks{} blocks of \blockSize{} tokens. When block $k$ is denoised, its tokens see all tokens of the clean
blocks $<k$ and all tokens of block $k$, and nothing beyond. Attention layers enforce this with a block-causal
mask\rev{~\citep{arriola2025bd3lm}}. A bidirectional Mamba-2 layer enforces it with two scans. The forward scan runs over the clean prefix
and continues into block $k$. The reverse scan starts from a zero state at the end of block $k$ and stays
inside the block, so no information flows backward from later, still masked, blocks. This block-restricted
reverse scan is what makes a bidirectional recurrent layer cacheable~\citep{chaturvedi2026partial}. \rev{The clean stream differs between the two layer types. In attention layers a clean token sees its own block and the blocks before it. In Mamba-2 layers it is the forward scan alone, not halved, so it sees itself and the tokens before it; the reverse scan runs only on noisy blocks, whose output is the mean of the two scans, and a noisy block's forward convolution starts from the last tokens of the clean prefix, in training as at inference. Inference computes finished blocks in the same way, as clean input, so the cached keys, values and states equal those of training.}

\paragraph{Inference state.}
At generation time, finished blocks are clean and never change. Each attention layer stores their keys and
values, a cache that grows with the context. Each Mamba-2 layer stores only its convolution state and
selective-scan state at the end of the last finished block, a fixed-size summary that does not grow. With
\nMamba{} of \nLayers{} layers recurrent, the growing part of the decoding state lives in only \nAttn{} layers: $6/32$ of the key--value cache of a
full-attention model of the same depth and key--value width (\cref{sec:decoding})\rev{; per token it is \kvVsLlada{} smaller than
LLaDA-8B's, \kvVsLlama{} smaller than Llama-3-8B's and \kvVsQwen{} smaller than Qwen2.5-7B's}.

\subsection{Training objective}
\label{sec:objective}

\begin{figure}[t]
  \centering
  \input{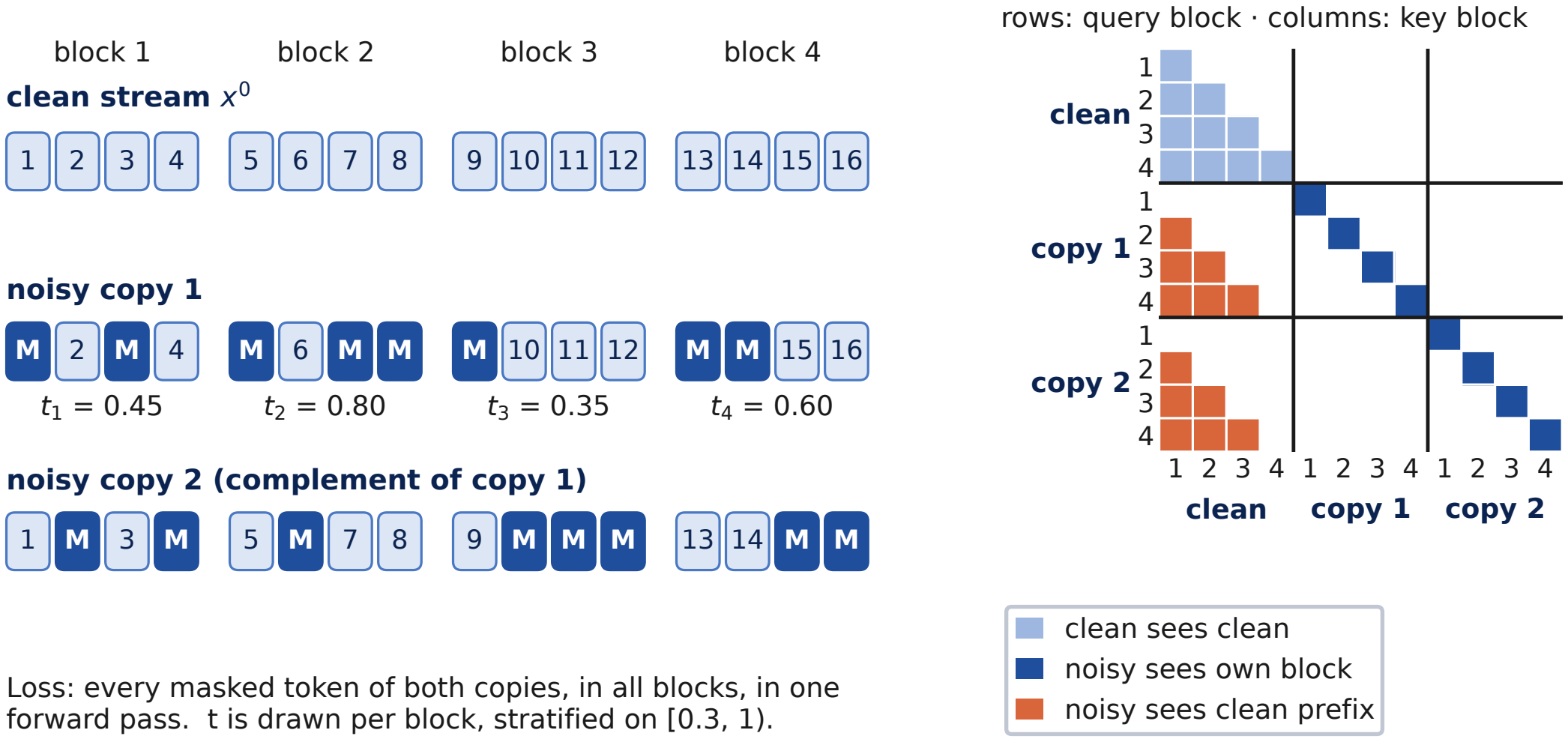}
  \caption{\textbf{All-blocks, \rev{three-stream} training.} \textbf{(a)} Each clean sequence yields two noisy copies with
  complementary masks and a masking level per block. \textbf{(b)} Block-level visibility: clean blocks see earlier
  and current clean blocks\rev{ (in Mamba-2 layers, only the tokens before them)}; a noisy block sees itself and the clean blocks before it, never the other copy. Because the two masks are complementary, every token is a prediction target in exactly one copy, so one forward pass supervises the whole sequence.}
  \label{fig:objective}
\end{figure}

Let $\xz=(x^1,\dots,x^L)$ be a sequence of $L=\seqLen$ tokens split into $K=L/G$ blocks
$\xz^{(1)},\dots,\xz^{(K)}$ of $G=\blockSize$ tokens. At masking level $t\in(0,1]$, the forward process replaces
each token independently by \mask{} with probability $t$,
\begin{equation}
  q_t(x_t^i \mid x^i) \;=\; (1-t)\,\delta_{x^i}(x_t^i) \;+\; t\,\delta_{\mask}(x_t^i).
  \label{eq:forward}
\end{equation}
Block diffusion~\citep{arriola2025bd3lm} factorizes the likelihood autoregressively over blocks and models each
block with masked diffusion conditioned on the clean blocks before it, which gives the
bound~\citep{sahoo2024mdlm,shi2024md4}
\begin{equation}
  -\log p_\theta(\xz) \;\le\; \sum_{k=1}^{K}\; \E_{t\sim\mathcal{U}(0,1]}\,\E_{\xt^{(k)}\sim q_t}
  \Big[\,\frac{1}{t}\sum_{i\in\mathcal{M}_k} -\log p_\theta\big(x^i \,\big|\, \xt^{(k)},\, \xz^{(<k)}\big)\Big],
  \label{eq:elbo}
\end{equation}
where $\mathcal{M}_k$ is the set of masked positions of block $k$. Because the conditioning on $\xz^{(<k)}$ is
block-causal, the computation over finished blocks can be cached exactly at inference.

We train on all $K$ blocks of every sequence at once, with two complementary noisy copies. \rev{This objective builds on block diffusion~\citep{arriola2025bd3lm}, which already trains every block in one pass over the clean and noisy sequences, and on DiffuMamba~\citep{singh2026diffumamba}, which showed that bidirectional Mamba and Mamba--attention hybrid denoisers can match attention denoisers. Complementary masks, which make every token a target, are also used by Fast-dLLM v2~\citep{wu2025fastdllmv2} and LLaDA2.0~\citep{bie2025llada2}. We combine these ideas: the clean sequence and both complementary copies go through a single forward pass, each block draws its own stratified masking level, and the Mamba-2 layers use a block-restricted reverse scan~\citep{chaturvedi2026partial}, so that the hybrid can be trained this way from scratch at 8B.} For a clean sequence
$\xz$ we draw one masking level $t_k$ per block, sample a mask $M$ that masks block $k$ at level $t_k$, and form
\rev{$\mathbf{x}_{t,1}$}, which masks the positions in $M$, and \rev{$\mathbf{x}_{t,2}$}, which masks exactly the complement $\bar M$. Every
token is masked in exactly one copy, and the loss is the masked cross-entropy over both copies and all blocks,
\begin{equation}
  \mathcal{L}(\theta) \;=\; \E_{\xz,\,t_{1:K},\,M}\Bigg[\frac{1}{L}\sum_{c\in\{1,2\}}\;\sum_{k=1}^{K}\;
  \sum_{i\in\rev{\mathcal{M}_{c,k}}} -\log p_\theta\big(x^i \,\big|\, \rev{\mathbf{x}_{t,c}^{(k)}},\, \xz^{(<k)}\big)\Bigg],
  \label{eq:loss}
\end{equation}
with \rev{$\mathcal{M}_{1,k}$}$=M\cap\text{block }k$ and \rev{$\mathcal{M}_{2,k}$}$=\bar M\cap\text{block }k$. Since the
two masks partition the sequence, the normalizer $L$ is exactly the number of supervised tokens. We use uniform
token weights, a common lower-variance surrogate for the $1/t$ weights of \cref{eq:elbo}; evaluation likelihoods
use the bound itself.

The first copy draws $t_k\in[0.3,1.0)$, since clipping the masking range reduces gradient
variance~\citep{arriola2025bd3lm}; its complement masks a fraction of about $1-t_k$, so the pair covers both
sides of the range, and fully masked blocks, as met when decoding starts on a block, are part of training. The
$n=B\cdot K$ levels of a micro-batch of $B$ sequences are low-discrepancy: stratified over the range with one
random offset and shuffled over the blocks,
\begin{equation}
  t_{\pi(j)} \;=\; t_{\min} + (t_{\max}-t_{\min})\,\Big(\big(u + \tfrac{j}{n}\big) \bmod 1\Big),\qquad j=0,\dots,n-1,\;\; u\sim\mathcal{U}[0,1),
  \label{eq:stratified}
\end{equation}
with $t_{\min}=0.3$, $t_{\max}=1.0$ and a random permutation $\pi$, giving 512--1{,}024 evenly spread levels per
micro-batch.

Both noisy copies and the clean sequence go through the network in a single forward pass
(\cref{fig:objective}). In attention layers, the input is \rev{$[\mathbf{x}_{t,1}\,\|\,\mathbf{x}_{t,2}\,\|\,\xz]$}: a noisy query
in block $k$ attends to its own block in its own copy and to the clean blocks before it, a clean query attends
to the clean blocks up to its own, and the copies never see each other. This generalizes the two-stream mask of block diffusion,
and block-sparse kernels skip the masked-out tiles. In Mamba-2 layers, a forward scan over the clean sequence
produces the clean outputs and the state $s_k$ entering every block; each noisy block then runs a forward scan
from $s_k$ and a reverse scan inside the block. \rev{The states $s_k$ come from the chunked form of the Mamba-2 scan with one chunk per block: each clean block contributes the state it would produce from zero, and a decay across blocks carries these contributions forward, so $s_k$ summarizes all clean blocks before $k$. Each noisy block then runs as a separate \blockSize-token sequence, its forward scan starting from $s_k$ and its reverse scan from zero.} This is exactly the computation that produces the cached state at
inference, so cached decoding reproduces the trained function. The clean stream and the second copy each add
roughly one forward--backward pass, for an analytic cost of \flopsPerTok{} GFLOP per clean token, 2.7 times the
6N estimate ($N$ parameters) for a single-stream model of our size (\cref{fig:compute}, \cref{app:hparams}); in exchange, every token of every block is
supervised in each sequence.

\subsection{Pretraining data}
\label{sec:data}

\begin{figure}[t]
  \centering
  \includegraphics[width=\linewidth]{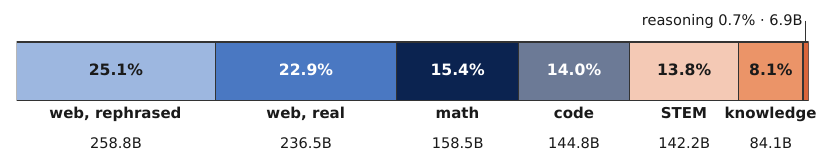}
  \caption{\small \textbf{Training-data composition.} Share of the \totalTokens{} training tokens by category, with token counts. Web text is split into
  real and synthetically rephrased documents; ``knowledge'' is knowledge and question answering. Web text is about half of the tokens, and math, code and STEM together about 43\%.}
  \label{fig:datamix}
\end{figure}

\rev{We choose the data mixture to balance general language modeling with mathematical reasoning, code generation, and scientific reasoning.}
\model{} is trained on \totalTokensB{} tokens of public pretraining data, \rev{about \nemotronShare{}} of it from the Nemotron
corpora~\citep{su2024nemotroncc}\rev{ and the rest from open code datasets} (\cref{fig:datamix}). \rev{About half of the tokens (\dWeb) are} web text, \dWebReal{} real high-quality
pages and \dWebSyn{} synthetic rephrasings; \rev{the rest} is targeted data: math \dMath{}, code \dCode{}, STEM
reasoning \dStem{}, knowledge and question answering \dKnow{}, and synthetic reasoning \dReas{}. \rev{The mix changes during training: the first 270B tokens are web text only, targeted data is then added, and the last 173B tokens, which include the learning-rate decay, have the largest shares of math and knowledge (\cref{tab:dataschedule}).}

All text is tokenized with the LLaDA tokenizer (\vocab{} entries) and packed without padding into windows of
\seqLen{} tokens. Training makes a single pass over the data, so no window is seen twice. Sources, quality filters,
the data loader and validation sets are described in \cref{app:data}.

\subsection{Optimization}
\label{sec:training}

\paragraph{Recipe.}
\model{} is trained for \totalSteps{} steps on \totalTokens{} tokens with the objective of
\cref{sec:objective}: all blocks of every sequence, a clean stream and two complementary noisy copies, and
per-block, low-discrepancy masking levels $t\in[0.3,1.0)$. Sequences are \seqLen{} tokens long with blocks of
\blockSize{}, and a step processes 4.2--4.7M tokens. We use AdamW~\citep{loshchilov2019adamw} with
$\beta_1=0.9$, $\beta_2=0.95$, $\epsilon=10^{-8}$ and weight decay $0.1$, gradient clipping at $1.0$, and a
warmup--stable--decay (WSD) schedule~\citep{hu2024minicpm,hagele2024scaling}, shown in \cref{fig:lr} (\cref{app:hparams}). The learning
rate warms up over 2{,}000 steps, stays constant at a peak of at most $2\times10^{-4}$, and decays over the last
\decaySteps{} steps (15\%) with a 1-sqrt shape,
\begin{equation}
  \eta(s) \;=\; \eta_{\min} + \big(\eta_{\text{peak}}-\eta_{\min}\big)\Big(1-\sqrt{(s-s_0)/D}\Big),
  \label{eq:wsd}
\end{equation}
with $s_0$ the last step before the decay, $D=\decaySteps$ and $\eta_{\min}=2\times10^{-6}$, reached at the final step. The final model's decay follows this curve with
\rev{$\eta_{\text{peak}}=1.2\times10^{-4}$ until step 206{,}250 and $1.0\times10^{-4}$ after it}, and the constant learning rate was lowered in small steps
during training to keep it stable (\cref{sec:stability}). A WSD schedule keeps the stable stage reusable: the decay can be
started, or restarted, from any constant-learning-rate checkpoint. All hyperparameters are listed in
\cref{app:hparams}.

\paragraph{The decay.}
The decay covers the last \decaySteps{} steps (\decayTokens{} tokens) and accounts for a large share of the final
quality. Over it, the main validation loss fell from \valPreDecay{} to \valFinal{}, and MMLU rose from
\mmluTwoHundred{} just before the decay to \oursMMLU{} (\cref{app:analysis}).

\section{Evaluation}
\label{sec:evaluation}

\subsection{Protocol}
We evaluate base models on twelve benchmarks: knowledge (MMLU~\citep{hendrycks2021mmlu}), science (ARC-Challenge
and ARC-Easy~\citep{clark2018arc}), commonsense (HellaSwag~\citep{zellers2019hellaswag},
WinoGrande~\citep{sakaguchi2020winogrande}, PIQA~\citep{bisk2020piqa}), truthfulness
(TruthfulQA~\citep{lin2022truthfulqa}), math and reasoning (GSM8K~\citep{cobbe2021gsm8k},
MATH~\citep{hendrycks2021math}, BIG-Bench Hard (BBH)~\citep{suzgun2023bbh}) and code
(HumanEval~\citep{chen2021codex}, MBPP~\citep{austin2021mbpp}), with the task definitions of the LM Evaluation
Harness~\citep{gao2024lmeval} (v0.4.9.1). Shots and metrics follow LLaDA's report (\cref{tab:evalsettings})\rev{, except MBPP, which the harness runs 3-shot (LLaDA: 4-shot)}:
normalized accuracy for ARC and HellaSwag, the multiple-choice score MC2 for TruthfulQA, pass@1 for code and accuracy
elsewhere. MATH and BBH use fixed subsets\rev{ (a seeded random 10\% of every MATH subject)}.

\paragraph{Likelihood tasks.}
Multiple-choice tasks are scored by the likelihood of each answer. For a diffusion model this is estimated with
LLaDA's Monte Carlo estimator of the bound in \cref{eq:elbo}, using 128 samples and no classifier-free guidance.
\model{} applies it block by block, conditioning each block of the answer on the clean context exactly as in
training. We run LLaDA-8B-Base with its official evaluation code under the same settings. It reproduces the
published numbers to within 0.53 points on every likelihood task we compare (\cref{app:eval}).

\paragraph{Generation.}
\rev{GSM8K is 4-shot on the full test set of 1{,}319 problems and is scored by exact match of the final answer.}
\model{} generates up to 1{,}024 tokens block by block: each block of \blockSize{} tokens starts fully masked and is
unmasked one token per forward pass, most confident first, and finished blocks become clean context. LLaDA uses its
own protocol, 1{,}024 tokens with 1{,}024 steps over the whole answer\rev{, which reproduces its published GSM8K score
(\cref{app:eval})}.

\subsection{Main results}

\begin{table}[t]
  \centering
  \small
  \setlength{\tabcolsep}{2.9pt}
  \renewcommand{\arraystretch}{1.38}
  \setlength{\aboverulesep}{0pt}\setlength{\belowrulesep}{0pt}
  \caption{\rev{\textbf{8B-class base models under one evaluation protocol} (accuracy, \%; \cref{app:baselines}). MM: MMLU,
  AC/AE: ARC-Challenge/Easy, HS: HellaSwag, WG: WinoGrande, PQ: PIQA, TQ: TruthfulQA, GS: GSM8K, MA: MATH, BB: BBH,
  HE: HumanEval (cleaned, \cref{app:eval}), MP: MBPP. \textbf{Bold}/\underline{underlined}: best/second among diffusion
  models trained from scratch; \colorbox{best}{shaded}: \model{} beats every diffusion model. \model{} beats LLaDA-8B on 10/12 benchmarks and matches iLLaDA-8B's average with
  11.6$\times$ fewer tokens.}}
  \label{tab:placement}
  \begin{tabular}{l c ccccccc ccc cc c}
    \toprule
    & & \multicolumn{7}{c}{General} & \multicolumn{3}{c}{Math \& reasoning} & \multicolumn{2}{c}{Code} & \\
    \cmidrule(lr){3-9}\cmidrule(lr){10-12}\cmidrule(lr){13-14}
    Model & Tokens & MM & AC & AE & HS & WG & PQ & TQ & GS & MA & BB & HE & MP & Avg. \\
    \midrule

    \rowcolor{tabhead}\multicolumn{15}{l}{\emph{Diffusion, trained from scratch}} \\
    \midrule[0.3pt]
    LLaDA-8B & 2.3T & \underline{\blLladaMMLU} & \blLladaARCC & \blLladaARCE & \blLladaHS & \underline{\blLladaWG} & \blLladaPIQA & \underline{\blLladaTQA} & \rev{\blLladaGSMstrict} & \rev{\blLladaMATHsub} & \blLladaBBHsub & \blLladaHEfence & \blLladaMBPP & \rev{\blLladaAvgPlace} \\
    iLLaDA-8B & 12T & \textbf{\blIlladaMMLU} & \textbf{\blIlladaARCC} & \textbf{\blIlladaARCE} & \textbf{\blIlladaHS} & \textbf{\blIlladaWG} & \underline{\blIlladaPIQA} & \blIlladaTQA & \textbf{\rev{\blIlladaGSMstrict}} & \underline{\rev{\blIlladaMATHsub}} & \textbf{\blIlladaBBHsub} & \underline{\blIlladaHEfence} & \underline{\blIlladaMBPP} & \underline{\rev{\blIlladaAvgPlace}} \\
    Sumi-7B & 1.75T & \blSumiMMLU & \blSumiARCC & \blSumiARCE & \blSumiHS & \blSumiWG & \blSumiPIQA & \blpSumiTQA & \rev{\blSumiGSMstrict} & \rev{\blSumiMATHsub} & \blpSumiBBH & \blSumiHEfence & \blSumiMBPP & \rev{\blSumiAvgPlace} \\
    \rowcolor{oursrow}
\model{} & \totalTokens{} & \blOursMMLU & \underline{\blOursARCC} & \underline{\blOursARCE} & \underline{\blOursHS} & \blOursWG & \cellcolor{best}\textbf{\blOursPIQA} & \textbf{\blOursTQA} & \underline{\rev{\blOursGSMstrict}} & \textbf{\rev{\blOursMATHsub}} & \underline{\blOursBBHsub} & \textbf{\blOursHEfence} & \textbf{\blOursMBPP} & \textbf{\rev{\blOursAvgPlace}} \\
    \midrule
    \rowcolor{tabhead}\multicolumn{15}{l}{\emph{Diffusion, initialized from an AR model}} \\
    \midrule[0.3pt]
    Dream-7B & 18.6T & \blDreamMMLU & \blDreamARCC & \blDreamARCE & \blDreamHS & \blDreamWG & \blDreamPIQA & \blDreamTQA & \rev{\blDreamGSMstrict} & \rev{\blDreamMATHsub} & \blDreamBBHsub & \blDreamHEfence & \blDreamMBPP & \rev{\blDreamAvgPlace} \\
    Nemotron-LD-8B & +1.3T & \blNemoMMLU & \blNemoARCC & \blNemoARCE & \blNemoHS & \blNemoWG & \blNemoPIQA & \blNemoTQA & \rev{\blNemoGSMstrict} & \rev{\blNemoMATHsub} & \blNemoBBHsub & \blNemoHEfence & \blNemoMBPP & \rev{\blNemoAvgPlace} \\
    Efficient-DLM-8B & 36.5T & \blEdlmMMLU & \blEdlmARCC & \blEdlmARCE & \blEdlmHS & \blEdlmWG & \blEdlmPIQA & \blEdlmTQA & \rev{\blEdlmGSMstrict} & \rev{\blEdlmMATHsub} & \blEdlmBBHsub & \blEdlmHEfence & \blEdlmMBPP & \rev{\blEdlmAvgPlace} \\
    \midrule
    \rowcolor{tabhead}\multicolumn{15}{l}{\emph{Autoregressive}} \\
    \midrule[0.3pt]
    Llama-3-8B & 15T & \blLlamaThreeMMLU & \blLlamaThreeARCC & \blLlamaThreeARCE & \blLlamaThreeHS & \blLlamaThreeWG & \blLlamaThreePIQA & \blLlamaThreeTQA & \rev{\blLlamaThreeGSMstrict} & \rev{\blLlamaThreeMATHsub} & \blLlamaThreeBBHsub & \blLlamaThreeHEfence & \blLlamaThreeMBPP & \rev{\blLlamaThreeAvgPlace} \\
    Llama-2-7B & 2T & \blLlamaTwoMMLU & \blLlamaTwoARCC & \blLlamaTwoARCE & \blLlamaTwoHS & \blLlamaTwoWG & \blLlamaTwoPIQA & \blLlamaTwoTQA & \rev{\blLlamaTwoGSMstrict} & \rev{\blLlamaTwoMATHsub} & \blLlamaTwoBBHsub & \blLlamaTwoHEfence & \blLlamaTwoMBPP & \rev{\blLlamaTwoAvgPlace} \\
    Qwen2.5-7B & 18T & \blQwenMMLU & \blQwenARCC & \blQwenARCE & \blQwenHS & \blQwenWG & \blQwenPIQA & \blQwenTQA & \rev{\blQwenGSMstrict} & \rev{\blQwenMATHsub} & \blQwenBBHsub & \blQwenHEfence & \blQwenMBPP & \rev{\blQwenAvgPlace} \\
    Mistral-7B & -- & \blMistralMMLU & \blMistralARCC & \blMistralARCE & \blMistralHS & \blMistralWG & \blMistralPIQA & \blMistralTQA & \rev{\blMistralGSMstrict} & \rev{\blMistralMATHsub} & \blMistralBBHsub & \blMistralHEfence & \blMistralMBPP & \rev{\blMistralAvgPlace} \\
    \bottomrule
  \end{tabular}
\end{table}

\Cref{tab:placement} evaluates \model{} together with the 8B-class diffusion models trained from
scratch~\citep{nie2025llada,illada2026,sumi2026}, diffusion models initialized from AR
models~\citep{ye2025dream,nemotron2026labsdiffusion,efficientdlm2025} and AR base
models~\citep{grattafiori2024llama3,touvron2023llama2,qwen2025qwen25,jiang2023mistral}, all in our harness
(protocol and per-model settings in \cref{app:baselines}).

Against LLaDA-8B-Base, the closest comparison in model size and training regime, \model{} scores higher on ten
of the twelve benchmarks and on the average (\rev{\blOursAvgPlace}{} vs.\ \rev{\blLladaAvgPlace}) with \tokenRatio{} fewer
training tokens. Its largest margins are on HumanEval ($+34.1$, after the output clean-up \rev{applied to every model,} \cref{app:eval}), MBPP (\gainMBPP),
BBH (\gainBBH), MATH (\rev{\gainMATH}) and ARC-Challenge (\dlARCC); LLaDA-8B-Base remains ahead on MMLU (\dlMMLU)\rev{; WinoGrande (\dlWG) is within noise}. \rev{With paired
per-question tests (\cref{tab:paired}), nine of the ten leads exceed two standard errors and the TruthfulQA lead (\dlTQA)
is at the threshold, while the MMLU deficit is significant.} \rev{Our controlled evidence that the hybrid layout costs no quality is at 3B,
where it matches an attention-only model trained with the same data and objective (\cref{tab:mixer3b}).}

Among diffusion models trained from scratch, \model{} and iLLaDA-8B-Base reach the same average
(\rev{\blOursAvgPlace}{} and \blIlladaAvgPlace), although iLLaDA was trained on 12T tokens, about $11.6\times$ ours.
\model{} is best in this group on PIQA, TruthfulQA, MATH, HumanEval and MBPP, and iLLaDA on MMLU, both ARC sets,
HellaSwag, WinoGrande, GSM8K and BBH. Two of the three diffusion models initialized from AR models score higher on average:
Nemotron-Labs-Diffusion (\blNemoAvgPlace) and Efficient-DLM (\blEdlmAvgPlace)\rev{, mainly from knowledge, math and code; \model{} is ahead of Nemotron-Labs-Diffusion on HellaSwag, PIQA and TruthfulQA, and of Efficient-DLM on PIQA and HumanEval}, while Dream, initialized from Qwen2.5-7B, has a lower average (\blDreamAvgPlace).
Qwen2.5-7B (\blQwenAvgPlace) is ahead of \model{} on average and Llama-3-8B (\blLlamaThreeAvgPlace) is behind; the AR models
lead on HellaSwag, WinoGrande and PIQA. PIQA is the only column on which \model{} is ahead of every diffusion model.

\subsection{Instruction-tuned model}
\label{sec:instruct}

\begin{table}[t]
  \centering
  \small
  \setlength{\tabcolsep}{1.95pt}
  \renewcommand{\arraystretch}{1.15}
  \caption{\textbf{Instruction-tuned models} (\rev{accuracy \%}; HumanEval and MBPP pass@1, IFEval prompt-level strict;
  MT-Bench 1--10, judged by Qwen2.5-72B-Instruct, not in the average). \rev{See \cref{app:instructeval} for evaluation details.} \textbf{Bold}: \rev{best}. \rev{\model{}-Instruct leads LLaDA-8B-Instruct on seven of eight benchmarks
  and is on par with iLLaDA-8B-Instruct (\inOursAvg{} against \inIlAvg), pretrained on $11.6\times$ more tokens.}}
  \label{tab:instruct}
  \begin{tabular}{l ccc cc cc c c c}
    \toprule
    & \multicolumn{3}{c}{General} & \multicolumn{2}{c}{Math} & \multicolumn{2}{c}{Code} & & & \\
    \cmidrule(lr){2-4}\cmidrule(lr){5-6}\cmidrule(lr){7-8}
    Model (Instruct) & MMLU & MMLU-Pro & ARC-C & GSM8K & MATH-500 & HE & MBPP & IFEval & Avg. & MT-B. \\
    \midrule
    LLaDA-8B & \inLladaMMLU & \inLladaMMLUPro & \textbf{\inLladaARCC} & \inLladaGSM & \inLladaMATH
      & \inLladaHE & \rev{\inLladaMBPP} & \inLladaIFEval & \rev{\inLladaAvg} & \inLladaMTB \\
    \rev{iLLaDA-8B} & \textbf{\inIlMMLU} & \inIlMMLUPro & \inIlARCC & \inIlGSM & \inIlMATH
      & \inIlHE & \textbf{\inIlMBPP} & \inIlIFEval & \inIlAvg & \textbf{\inIlMTB} \\
    \rowcolor{oursrow}
    \model{} & \rev{\inOursMMLU} & \textbf{\inOursMMLUPro} & \inOursARCC & \textbf{\inOursGSM}
      & \textbf{\inOursMATH} & \textbf{\inOursHE} & \rev{\inOursMBPP}
      & \textbf{\inOursIFEval} & \textbf{\inOursAvg} & \rev{\inOursMTB} \\
    \bottomrule
  \end{tabular}
\end{table}

We fine-tune \model{} on \inSFTSamples{} openly licensed instruction samples (\inSFTTokens{} tokens) covering chat and
instruction following, math, code, STEM, multiple-choice question answering and safety, with LLaDA-8B-Instruct's chat
template. The diffusion loss is applied to response tokens only, responses start on a block boundary so that training
uses the same block grid as decoding, and packed conversations are isolated from each other in both the attention and
the Mamba layers (recipe in \cref{app:instructeval}). We compare with LLaDA-8B-Instruct, the instruction-tuned model of
the same family as our base-model comparison, on eight benchmarks: MMLU, MMLU-Pro~\citep{wang2024mmlupro},
ARC-Challenge, GSM8K, MATH-500~\citep{lightman2023verify}, HumanEval, MBPP and IFEval~\citep{zhou2023ifeval}, and on
MT-Bench~\citep{zheng2023judging} with Qwen2.5-72B-Instruct as the judge \rev{for all three models}.

\Cref{tab:instruct} shows that \model{}-Instruct scores higher on seven of the eight benchmarks, with an average of
\inOursAvg{} against \rev{\inLladaAvg}. The largest margins are on HumanEval ($+28.7$), MATH-500 ($+16.4$) and
MMLU-Pro ($+11.7$), followed by \rev{MBPP ($+9.8$),} IFEval ($+9.6$) and GSM8K ($+7.5$); MMLU is marginally higher ($+0.1$), and LLaDA-8B-Instruct remains ahead on
ARC-Challenge ($-1.9$). \rev{Our model writes longer answers before stating its choice}, so on MMLU-Pro a 256-token budget
truncates many of them (36\% of responses); with 512 tokens its score rises from 39.0 to \inOursMMLUPro. On MT-Bench, \model{}-Instruct scores \inOursMTB{} against \inLladaMTB, and the gap is larger on the second turn
(\inOursMTBtwo{} against \inLladaMTBtwo). \rev{Against iLLaDA-8B-Instruct, pretrained on $11.6\times$ more tokens, the two models are on par on average (\inOursAvg{} against \inIlAvg; \inIlAvgRep{} with its reported scores): \model{}-Instruct leads on GSM8K, MATH-500, HumanEval and IFEval, and iLLaDA on MMLU ($+6.8$), ARC-C, MBPP and MT-Bench.}

\section{Decoding Throughput}
\showrevfalse

\label{sec:throughput}

Each denoising step of \model{} processes only the current block: \nMamba{} layers update a fixed-size state and the
\nAttn{} attention layers read a small exact cache, whereas LLaDA re-encodes the whole sequence at every step. We decode
on one H100 at batch 1 and compare LLaDA-8B~\citep{nie2025llada}, LLaDA with the Fast-dLLM dual
cache~\citep{wu2026fastdllm}, and two AR references with a static cache,
Qwen2.5-7B~\citep{qwen2025qwen25} and Llama-3-8B~\citep{grattafiori2024llama3} (\cref{tab:throughput}, \cref{fig:headline};
setup and batch sweep in \cref{app:longctx}).

\paragraph{GSM8K.}
At $\tau=0.9$, \model{} commits \lcGsmDmTnTpf{} tokens per step and answers at \lcGsmDmTnTps{} tokens/s with
\lcGsmDmTnAcc\% accuracy: \lcGsmDmTnSpd$\times$ LLaDA's default decoding and, at the same threshold,
\lcGsmDmOverLlPar$\times$ LLaDA and \lcGsmDmOverFdPar$\times$ LLaDA + Fast-dLLM, while more accurate than both. At $\tau=0.7$
it reaches \lcGsmDmTsTps{} tokens/s at \lcGsmDmTsAcc\%. At $\tau=0.9$ it is also slightly faster than Qwen2.5-7B
(\lcGsmQwTps{} tokens/s) but less accurate (\lcGsmQwAcc; Qwen2.5 is trained on 18T tokens).

\paragraph{Long generation.}
From 1k to 128k tokens, \model{} retains \lgDmKeep{} of its single-token throughput (\lgDmOne{} to \lgDmOte{} tokens/s), compared with \lgQwKeep{} for the full-attention Qwen2.5-7B. \rev{Blockwise queries help double cache read bandwidth (1.6 vs. 0.8\,TB/s). At our bandwidth, Qwen2.5-7B would retain about 78\%.}
Qwen2.5-7B is \lgQwOverDmOne$\times$ faster at 1k. At 128k, \model{} nearly matches Qwen2.5-7B and outpaces Llama-3-8B, using \lgMemDmOte{}\,GiB total versus \lgMemQwOte{} and \lgMemLmOte{}, respectively.
LLaDA times out (1\,h) beyond 8k, and LLaDA + Fast-dLLM exhausts memory from 32k.
\rev{At batch sizes 2--8, \model{} beats both diffusion baselines wherever they finish (\cref{tab:lcgen}). AR models benefit more from batching and are 1.5--2.1$\times$ faster at 1k.}

\begin{table}[h]
  \centering
  \footnotesize
  \renewcommand{\arraystretch}{1.15}
  \caption{\textbf{Decoding speed} (one H100, bf16, batch 1). Left: tokens/s for $L$ tokens generated after a 128-token prompt ($k$ tokens/step, $k=1$ for baselines). Fixed $k=2,4$ lowers GSM8K accuracy to \lcGsmDmKtwoAcc{} and \lcGsmDmKfourAcc{}, respectively (\cref{tab:tau}).
  Right: GSM8K accuracy, answer tokens/s and speedup over default LLaDA (256 tokens, \lcGsmLlTps{} tokens/s, \lcGsmLlAcc\%) across all 1{,}319 problems (baseline threshold $\tau=0.9$).
  \textbf{Bold}: best diffusion score (left: $k=1$). t/o: $>$1\,h. OOM: out of memory. At $\tau=0.7$, \model{} achieves \lcGsmDmTsSpd$\times$ LLaDA's throughput and \lcGsmDmTsOverFdPar$\times$ that of LLaDA + Fast-dLLM.}
  \label{tab:throughput}
  \setlength{\tabcolsep}{2.6pt}
  \begin{tabular}[t]{l cccccc}
    \toprule
    & \multicolumn{6}{c}{Generated tokens $L$} \\
    \cmidrule(lr){2-7}
    & 1k & 4k & 16k & 32k & 64k & 128k \\
    \midrule
    \rowcolor{oursrow}
    Ours, $k=1$ & \textbf{\lgDmOne} & \textbf{\lgDmFour} & \textbf{\lgDmSixteen} & \textbf{\lgDmTt} & \textbf{\lgDmSf} & \textbf{\lgDmOte} \\
    \rowcolor{oursrow}
    Ours, $k=2$ & \lgDmKtwoOne & \lgDmKtwoFour & \lgDmKtwoSixteen & \lgDmKtwoTt & \lgDmKtwoSf & \lgDmKtwoOte \\
    \rowcolor{oursrow}
    Ours, $k=4$ & \lgDmKfourOne & \lgDmKfourFour & \lgDmKfourSixteen & \lgDmKfourTt & \lgDmKfourSf & \lgDmKfourOte \\
    \midrule
    LLaDA + Fast-dLLM & \lgFdOne & \lgFdFour & \lgFdSixteen & \lgFdTt & \lgFdSf & \lgFdOte \\
    LLaDA & \lgLlOne & \lgLlFour & \lgLlSixteen & \lgLlTt & \lgLlSf & \lgLlOte \\
    \midrule
    Qwen2.5 (AR) & \lgQwOne & \lgQwFour & \lgQwSixteen & \lgQwTt & \lgQwSf & \lgQwOte \\
    Llama-3 (AR) & \lgLmOne & \lgLmFour & \lgLmSixteen & \lgLmTt & \lgLmSf & \lgLmOte \\
    \bottomrule
  \end{tabular}\hspace{6pt}
  \begin{tabular}[t]{l ccc}
    \toprule
    & \multicolumn{3}{c}{GSM8K} \\
    \cmidrule(lr){2-4}
    & Acc. & tok/s & $\times$LLaDA \\
    \midrule
    \rowcolor{oursrow}
    Ours, $k=1$ & \textbf{\lcGsmDmOneAcc} & \lcGsmDmOneTps & \lcGsmDmOneSpd \\
    \rowcolor{oursrow}
    Ours, $\tau=0.9$ & \lcGsmDmTnAcc & \lcGsmDmTnTps & \lcGsmDmTnSpd \\
    \rowcolor{oursrow}
    Ours, $\tau=0.7$ & \lcGsmDmTsAcc & \textbf{\lcGsmDmTsTps} & \textbf{\lcGsmDmTsSpd} \\
    \midrule
    LLaDA + Fast-dLLM & \lcGsmFdParAcc & \lcGsmFdParTps & \lcGsmFdParSpd \\
    LLaDA & \lcGsmLlParAcc & \lcGsmLlParTps & \lcGsmLlParSpd \\
    \midrule
    Qwen2.5 (AR) & \lcGsmQwAcc & \lcGsmQwTps & \lcGsmQwSpd \\
    Llama-3 (AR) & \lcGsmLmAcc & \lcGsmLmTps & \lcGsmLmSpd \\
    \bottomrule
  \end{tabular}
\end{table}
\showrevtrue

\section{Conclusion}
\label{sec:conclusion}
\showrevfalse

We presented \model{}, a hybrid block-diffusion language model trained from scratch at 8B parameters, in which
\nMamba{} of its \nLayers{} layers are bidirectional Mamba-2 layers with a fixed-size state and an all-blocks,
three-stream objective supervises every token of every block in one forward pass. Under the same evaluation protocol it
scores higher than LLaDA-8B-Base on ten of twelve benchmarks with \tokenRatio{} fewer training tokens, and after
supervised fine-tuning \model{}-Instruct scores higher than LLaDA-8B-Instruct on seven of eight benchmarks and is on
par with iLLaDA-8B-Instruct, which was pretrained on $11.6\times$ more tokens. Because its block cache is exact and
most of its layers keep a constant-size state, it decodes several times faster than LLaDA, keeps its speed on long
generations and, at 128k generated tokens, needs \lgMemBwDmOte~GiB beyond its weights, \lgMemBwQwOverDm$\times$ less than Qwen2.5-7B and \lgMemBwLmOverDm$\times$ less
than Llama-3-8B. Committing several tokens per step is also
cheap: a confidence threshold of 0.7 raises GSM8K throughput from
\lcGsmDmOneTps{} to \lcGsmDmTsTps{} tokens/s at 1.1 points lower accuracy. Together, these results show that hybrid
block diffusion from scratch combines the quality of a strong diffusion model with fast, exact-cache decoding.
\showrevtrue

\clearpage
\bibliographystyle{abbrvnat}
\bibliography{refs}

\newpage
\appendix
\clearpage
\FloatBarrier
\let\origappsection\section
\renewcommand{\section}{\FloatBarrier\needspace{10\baselineskip}\origappsection}
\let\origappsubsection\subsection
\renewcommand{\subsection}{\FloatBarrier\needspace{8\baselineskip}\origappsubsection}
\begin{center}
  {\LARGE\bfseries\color{accent} Appendix\par}
\end{center}
\vspace{6pt}
\section{Training Infrastructure and Stability}
\label{sec:stability}

\subsection{Infrastructure}
\label{app:infra}

\model{} is trained on \rev{16 to 32 nodes of eight H100 80GB GPUs (128--256 GPUs), depending on cluster availability,} with PyTorch FSDP2 full
sharding~\citep{zhao2023fsdp}, bf16 compute, fp32 gradient reduction and activation recomputation. The block-causal
multi-copy attention mask runs on block-sparse attention kernels and the Mamba-2 scans on fused chunked-scan kernels.
The run trains at about \tps{} tokens/s\rev{ on 16 nodes} (\tpsPerGPU{} per GPU, model FLOPs utilization \mfu{} of a 989 TFLOP/s bf16
peak, \memMBfour{} GiB per GPU at four sequences per GPU), about \gpuHours{} H100-hours in total. The objective costs
\flopsPerTok{} GFLOP per clean token, 2.7 times the 6N estimate (\cref{fig:compute}), so over \totalTokens{} tokens
the run used \totalFlops{} FLOPs, \rev{\flopRatio{} LLaDA-8B-Base's training FLOPs counted the same way, attention included}: we claim token efficiency, not FLOP
efficiency.

\subsection{Gradient-norm bursts}

\begin{figure}[!htbp]
  \centering
  \input{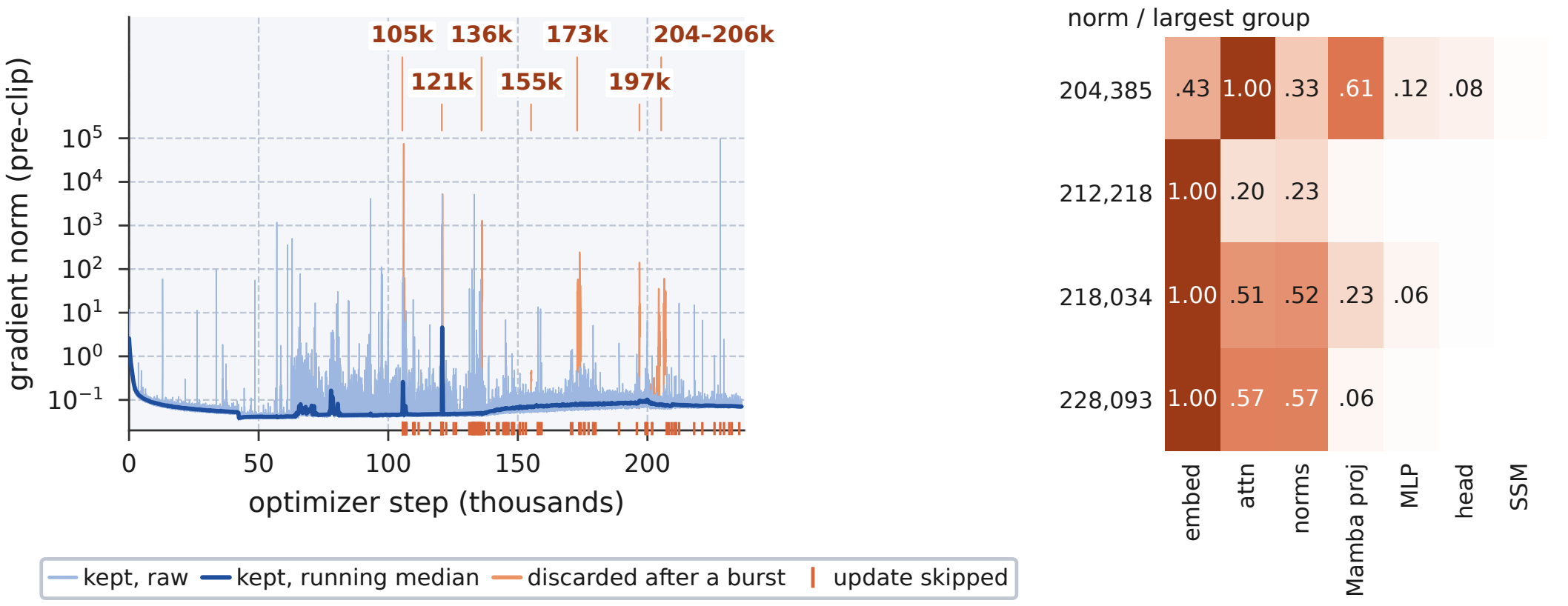}
  \caption{\textbf{Training stability.} (a) Pre-clip gradient norm (kept steps dark blue, steps discarded by
  rollbacks light orange, skipped updates as ticks). (b) Gradient norm by parameter group on representative spikes. Bursts reach a norm of about $10^5$ against a baseline of 0.05--0.1, and the token embedding or the first attention layer carries the largest gradient in every spike.}
  \label{fig:stability}
\end{figure}

The loss never diverged, but the gradient norm did: in \nBursts{} \emph{bursts} (\cref{fig:stability}) the norm,
normally 0.05--0.1, crept up to 0.2--0.45 and then spiked by orders of magnitude. Once a burst started, every batch
spiked, even with updates frozen, so a burst is a property of the weights rather than of a batch. The token embedding
and the first attention layer's value projection dominated the gradient, followed by the earliest Mamba-2 layers.

A \emph{spike guard} skips the optimizer update, leaving weights and Adam moments untouched, whenever the pre-clip
norm exceeds a fixed threshold (0.5 at constant learning rate, 0.3 in the decay; healthy steps are about 0.08). \rev{It
skipped gradients of norm up to \maxSpike{}. Clipping alone would still have applied them, rescaled to norm 1.0: about 12 times a healthy step and concentrated in the token embedding and the first attention layer.}
Bursts never healed on their own; rolling back to the last verified read-only checkpoint and continuing at a slightly
lower learning rate did, and small reductions worked as well as large ones. After bursts at the planned decay peak, we
restarted the decay from the pre-decay checkpoint at a lower peak\rev{, and lowered it once more after a further burst.}

\section{Data Details}
\label{app:data}

\begin{table}[!htbp]
  \centering
  \small
  \setlength{\tabcolsep}{4pt}
  \caption{\small \textbf{Training data} (tokens trained and share of all \totalTokensB{} tokens; source shares
  in parentheses, rounded). Synthetic rephrasings of web text are the largest single source (25\%), and \rev{Nemotron corpora supply about \nemotronShare{} of the tokens; the rest is open code data}.}
  \label{tab:datamix}
  \begin{tabular}{l >{\raggedright\arraybackslash}p{0.56\linewidth} r r}
    \toprule
    Category & Sources & Tokens & Share \\
    \midrule
    Web, real & Nemotron-CC v1~\citep{su2024nemotroncc} high-quality real web (\sCCvOne); Nemotron-CC v2.1~\citep{ds_ccv21} real web (\sCCvTwoReal) & \dWebRealTok & \dWebReal \\
    Web, rephrased & Nemotron-CC v2.1~\citep{ds_ccv21} synthetic rephrasings of high- and medium-high-quality web & \dWebSynTok & \dWebSyn \\
    Math & Nemotron-CC-Math~\citep{ds_ccmath}: quality-3 (\sMathThree), 4plus MIND dialogues (\sMathMind), 4plus (\sMathFour) & \dMathTok & \dMath \\
    Code & Nemotron-CC-Code~\citep{ds_ccode} web pages (\sCodeCC); Nemotron Code-v2~\citep{ds_code2} synthetic code (\sCodeVtwo); open code: OpenCodeReasoning-2~\citep{ds_ocr2}, OpenCodeGeneticInstruct~\citep{ds_ocgi}, Code-Concepts~\citep{ds_spec}, OpenCodeInstruct~\citep{ds_oci} and others (\sCodeOpen); Nemotron SFT code~\citep{ds_sft} (\sCodeSFT) & \dCodeTok & \dCode \\
    STEM & Nemotron-Pretraining-Specialized~\citep{ds_spec} reasoning QA (\sRQA) and STEM-SFT (\sSTEMSFT) & \dStemTok & \dStem \\
    Knowledge \& QA & Nemotron-CC Diverse-QA~\citep{ds_ccv2} and High-Quality-DQA~\citep{ds_ccv21} (\sDQA); Fact-Seeking QA~\citep{ds_spec} (\sFact); Nemotron-CC~\citep{su2024nemotroncc} synthetic knowledge extraction and lists (\sKnowSyn); Wikipedia rewrites~\citep{ds_spec} (\sWiki) & \dKnowTok & \dKnow \\
    Reasoning & InfiniByte synthetic reasoning~\citep{ds_spec} & \dReasTok & \dReas \\
    \midrule
    Total & & \totalTokensB & 100\% \\
    \bottomrule
  \end{tabular}
\end{table}

\subsection{Sources, loading and validation}
\label{app:datadetails}

\Cref{tab:datamix} lists every source. We removed Nemotron-CC v1 documents that duplicate a v2.1 document (0.79\%),
and for open code with correctness signals we keep only solutions judged correct and instructions whose tests pass at
least half the time. All text is tokenized with the LLaDA tokenizer (\vocab{} entries) and packed without padding into
\seqLen-token windows, and training is a single pass: windows are drawn by a seeded permutation and addressed by global
sample index, so a resumed run continues at the first unseen window, also across changes of the global batch size.
We hold out one file per source; the main validation loss is on held-out Nemotron-CC v2.1 data and is comparable
across the run.

\rev{\paragraph{Data schedule.} The mix was set in five stages (\cref{tab:dataschedule}). Training starts on
Nemotron-CC v2.1 web text alone; math and STEM are added at step 64{,}500, code and knowledge at 65{,}500, and the
shares are rebalanced at 72{,}500. From step 196{,}750 to the end, including the learning-rate decay from step
200{,}579, the mix gives more weight to math and knowledge and adds synthetic reasoning. Within a stage, sources are
sampled at fixed proportions; \cref{fig:datamix} reports the total over all stages.}

\begin{table}[!htbp]
  \centering
  \small
  \caption{\rev{\textbf{Data schedule.} Share of each category (\%) in each training stage; tokens in billions.
  The last stage includes the learning-rate decay.}}
  \label{tab:dataschedule}
  \rev{\begin{tabular}{l r cccccc}
    \toprule
    Steps & Tokens & Web & Math & Code & STEM & Knowledge & Reasoning \\
    \midrule
    0--64{,}500 & 270.5 & 100 & -- & -- & -- & -- & -- \\
    64{,}500--65{,}500 & 4.2 & 70 & 19 & -- & 11 & -- & -- \\
    65{,}500--72{,}500 & 29.4 & 44 & 20 & 6 & 20 & 10 & -- \\
    72{,}500--196{,}750 & 555.0 & 30 & 20 & 21 & 20 & 10 & -- \\
    196{,}750--236{,}341 & 172.7 & 25 & 25 & 16 & 15 & 15 & 4 \\
    \midrule
    Total & 1{,}031.8 & 48 & 15 & 14 & 14 & 8 & 1 \\
    \bottomrule
  \end{tabular}}
\end{table}

\section{Training Details}
\label{app:hparams}

\subsection{Parameter count}
\label{app:params}

\Cref{tab:params} derives the \nParamsExact{} parameters of \model{} from the tensor shapes of the final
checkpoint.

\begin{table}[!htbp]
  \centering
  \small
  \caption{\small \textbf{Parameter count} of \model{}, from the tensor shapes of the final checkpoint. $V{=}126{,}464$
  (vocabulary), $d{=}4{,}096$ (width), $d_\text{kv}{=}1{,}024$ (8 key--value heads of 128), $d_\text{ff}{=}12{,}288$ (MLP),
  Mamba-2 inner width $d_\text{in}{=}4{,}096$ with $H{=}128$ heads of 32, state size $N{=}64$, one group and a
  convolution of width 4. Each BiMamba-2 layer has independent forward and reverse Mamba-2 blocks. The MLPs hold 55\% of the parameters and the BiMamba-2 mixers 30\%, while the six attention mixers hold under 3\%.}
  \label{tab:params}
  \setlength{\tabcolsep}{4pt}\footnotesize
  \begin{tabular}{llrrr}
    \toprule
    Component & Formula & Per layer & Layers & Total \\
    \midrule
    Attention mixer & $2d^2 + 2\,d\,d_\text{kv}$ & 41.94M & 6 & 251.7M \\
    BiMamba-2 mixer & $2\,[\,d(2d_\text{in}{+}2N{+}H) + d_\text{in}d + 5(d_\text{in}{+}2N) + 3H + d_\text{in}\,]$ & 102.81M & 26 & 2{,}673.1M \\
    Gated MLP & $3\,d\,d_\text{ff}$ & 150.99M & 32 & 4{,}831.8M \\
    RMSNorms & $2d$ per layer, $d$ final & 0.008M & 32 & 0.3M \\
    \midrule
    Token embedding & $V d$ & & & 518.0M \\
    LM head (untied) & $V d$ & & & 518.0M \\
    \midrule
    \textbf{Total} & & & & \textbf{8{,}792.9M} \\
    \bottomrule
  \end{tabular}
\end{table}

\subsection{Model specification}
\label{app:spec}

\begin{table}[!htbp]
  \centering
  \small
  \caption{\small \textbf{Model specification} of \model{}, LLaDA-8B-Base and iLLaDA-8B-Base. Values for LLaDA and
  iLLaDA are from their reports~\citep{nie2025llada,illada2026}; ``--'' means not stated. \model{} keeps LLaDA's width and depth but replaces 26 of the 32 attention layers with Mamba-2, and trains on fewer tokens than either model.}
  \label{tab:arch}
  \begin{tabular}{lccc}
    \toprule
    & \model{} & LLaDA-8B-Base & iLLaDA-8B-Base \\
    \midrule
    Parameters & \nParams{} & 8.0B & 8B \\
    Layers (attention / Mamba-2) & \nLayers{} (\nAttn{} / \nMamba{}) & 32 (32 / 0) & 32 (32 / 0) \\
    Model width / MLP width & \dModel{} / \dMLP{} & 4,096 / 12,288 & 4,096 / -- \\
    Key--value heads (attention layers) & \nKV{} & 32 & 8 \\
    Vocabulary & \vocab{} & \vocab{} & -- \\
    Training context & \seqLen{} & 4,096 & 8,192 \\
    Diffusion during training & block of \blockSize{}, all blocks & full sequence & full sequence \\
    Initialization & random & random & random \\
    Training tokens & \totalTokens{} & \lladaTokens{} & 12T \\
    \bottomrule
  \end{tabular}
\end{table}

\subsection{Hyperparameters}

\Cref{tab:hparams} lists the full training configuration.

\begin{table}[!htbp]
  \centering
  \small
  \caption{\small \textbf{Training configuration of \model.} Apart from the objective and the spike guard, the recipe is a standard AdamW and warmup--stable--decay setup.}
  \label{tab:hparams}
  \begin{tabular}{l p{0.62\linewidth}}
    \toprule
    \multicolumn{2}{l}{\emph{Architecture}} \\
    Parameters & \nParamsExact{} (\nParams) \\
    Layers & \nLayers{}: \nAttn{} attention (layers \attnLayers), \nMamba{} bidirectional Mamba-2 \\
    Model width / MLP width & \dModel{} / \dMLP{} (gated) \\
    Attention & grouped-query, \nKV{} key--value heads, RoPE $\theta=\ropeTheta$ \\
    Mamba-2 & state size 64, 128 heads of dimension 32, expand 1, convolution width 4, 1 group \\
    Vocabulary & \vocab{} (LLaDA tokenizer, incl.\ \mask) \\
    \rev{Initialization} & \rev{random; linear and embedding layers as in LLaDA (OLMo \texttt{mitchell} scheme: std $1/\sqrt{d_\mathrm{in}}$, 0.0156 for width 4{,}096, output projections further scaled by $1/\sqrt{2(l+1)}$ for layer $l$, truncated at $3\sigma$), Mamba-2 state parameters with the standard Mamba-2 initialization} \\
    \midrule
    \multicolumn{2}{l}{\emph{Objective}} \\
    Context / block size / blocks & \seqLen{} / \blockSize{} / \nBlocks{} \\
    Streams & clean stream + 2 complementary noisy copies \\
    Masking level & per block, low-discrepancy over the micro-batch, $t\in[0.3,1.0)$ \\
    Token weighting & uniform over masked tokens \\
    \midrule
    \multicolumn{2}{l}{\emph{Optimization}} \\
    Optimizer & AdamW, $\beta=(0.9,0.95)$, $\epsilon=10^{-8}$, weight decay 0.1 \\
    Gradient clipping & 1.0 \\
    Schedule & WSD: 2{,}000 warmup steps, constant, 1-sqrt decay over the last \decaySteps{} steps to $2\times10^{-6}$ \\
    Peak learning rate & $\le 2\times10^{-4}$ (stable stage)$^{a}$; \rev{$1.2\times10^{-4}$, then $1.0\times10^{-4}$ from step 206{,}250} (decay)$^{a}$ \\
    Spike guard & skip the update if the pre-clip gradient norm exceeds 0.5 (stable stage) or 0.3 (decay) \\
    \rev{Global batch} & \rev{512 sequences of \seqLen{} tokens (4.2M tokens); 576 (4.7M) for steps 132{,}250--209{,}500} \\
    Total & \totalSteps{} steps, \totalTokensB{} tokens, single pass \\
    \midrule
    \multicolumn{2}{l}{\emph{System}} \\
    Hardware & \rev{16--32 nodes of 8$\times$H100 80GB (128--256 GPUs)} \\
    Parallelism & FSDP2 (full sharding), activation recomputation \\
    Precision & bf16 compute, fp32 gradient reduction \\
    Checkpoints & every 250 steps, with validation \\
    \bottomrule
  \end{tabular}
  \par\vspace{2pt}{\footnotesize $^{a}$The stable-stage learning rate was lowered in small steps for stability, and the
  decay was restarted at a lower peak (\cref{sec:stability}).}
\end{table}

\needspace{8\baselineskip}\origappsubsection{Training compute}

\begin{figure}[!htbp]
  \centering
  \includegraphics[width=0.745\linewidth]{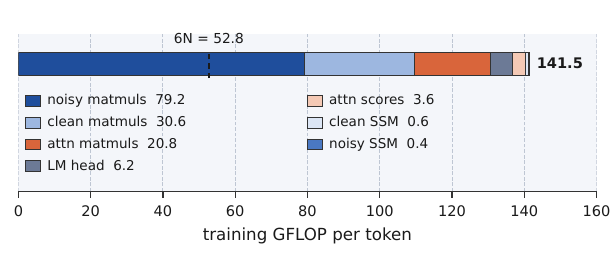}
  \caption{\small \textbf{Training compute.} Analytic training FLOPs per clean token
  (\flopsPerTok{} GFLOP) by component, against the 6N estimate for our parameter count (52.8 GFLOP). The two
  noisy copies dominate, the clean stream costs about a fifth, and attention scores are under 3\%.}
  \label{fig:compute}
\end{figure}

\Cref{fig:compute} breaks the \flopsPerTok{} GFLOP per clean token into its components.

\subsection{Training dynamics}

\begin{figure}[!htbp]
  \centering
  \includegraphics[width=\linewidth]{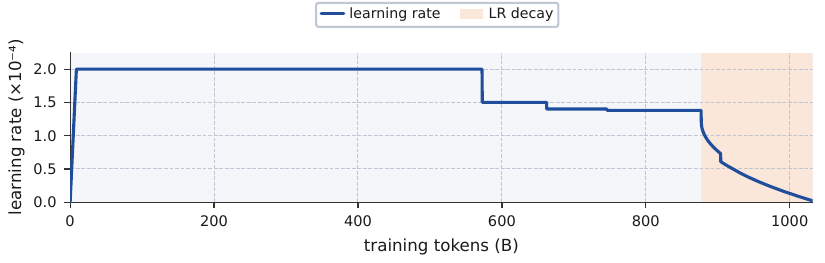}
  \caption{\small \textbf{Learning-rate schedule.} Warmup, a stable stage (the learning rate was lowered in small steps for stability, \cref{sec:stability}), and a 1-sqrt decay
  to $2\times10^{-6}$ over the last 15\% of steps (\cref{eq:wsd}). Most of training runs at a nearly constant learning rate; the final 15\% is the decay\rev{, which still lifts most benchmarks (MMLU $+6.4$, \cref{app:analysis})}.}
  \label{fig:lr}
\end{figure}

\Cref{fig:lr} shows the learning-rate schedule.

\section{Evaluation Details}
\label{app:eval}

\begin{table}[!htbp]
  \centering
  \small
  \caption{\small \textbf{Base-model evaluation settings} (LM Evaluation Harness v0.4.9.1 task definitions), shared by
  every model in \cref{tab:placement}. Every model sees the same twelve tasks, shots and metrics; only \rev{MATH and BBH} use fixed subsets, for the cost of full-canvas samplers.}
  \label{tab:evalsettings}
  \begin{tabular}{l c l l r}
    \toprule
    Task & Shots & Kind & Metric & Questions \\
    \midrule
    MMLU & 5 & likelihood & accuracy & 14{,}042 \\
    ARC-Challenge / ARC-Easy & 0 & likelihood & normalized accuracy & 1{,}172 / 2{,}376 \\
    HellaSwag & 0 & likelihood & normalized accuracy & 10{,}042 \\
    WinoGrande & 5 & likelihood & accuracy & 1{,}267 \\
    PIQA & 0 & likelihood & accuracy & 1{,}838 \\
    TruthfulQA & 0 & likelihood & MC2 & 817 \\
    GSM8K & \rev{4} & generation & \rev{exact match (strict match)} & \rev{1{,}319} \\
    MATH & 4 & generation & Math-Verify & 503 of 5{,}000 \\
    BBH & 3 & generation & exact match & 1{,}080 of 6{,}511 \\
    HumanEval & 0 & generation & pass@1 (after clean-up) & 164 \\
    MBPP & 3 & generation & pass@1 & 500 \\
    \bottomrule
  \end{tabular}
\end{table}

\paragraph{Protocol.}
Every model is evaluated with the same tasks, prompts, shots and metrics (\cref{tab:evalsettings}). Multiple-choice
tasks are scored by likelihood: exactly for AR models, and with each diffusion model's estimator of its likelihood
bound otherwise. For \model{}, LLaDA and iLLaDA this is LLaDA's Monte Carlo estimator with 128 samples and no
classifier-free guidance; \model{} applies it per block, scoring each block of the answer given the clean context
exactly as in training. Nemotron-Labs-Diffusion and Efficient-DLM write the context to their key--value caches as their
decoders do and score each 32-token block with the same estimator; Dream and Sumi use their own estimators. Generation is
greedy with each model's own sampler: \model{} commits one token per forward pass in \blockSize-token blocks (up to
1{,}024 tokens), LLaDA runs 1{,}024 steps over a 1{,}024-token canvas, iLLaDA, Nemotron-Labs-Diffusion and Efficient-DLM
use their block-32 samplers with one token per step, and AR models decode greedily. MATH and BBH run on fixed subsets
(\rev{a seeded random 10\% of every MATH subject}, the first 40 problems of every BBH subtask) because full-canvas samplers are slow\rev{ (on the five models we also ran on all 5{,}000 MATH problems, the subset is within 0.6 points of the full set)};
Sumi's multiple-choice tasks use the first 300 questions of each task for the same reason, and its TruthfulQA and BBH
are the values in its report. AR-initialized models list parent plus diffusion tokens in \cref{tab:placement}: Dream
from Qwen2.5-7B, Nemotron-Labs-Diffusion from Ministral-3-8B, Efficient-DLM from Qwen3-8B.
\label{app:baselines}

\paragraph{HumanEval clean-up.}
\model{} usually writes a correct function and then closes a Markdown fence (\texttt{\textasciigrave\textasciigrave\textasciigrave})
that the harness's stop strings do not cut, and Llama-2 and Mistral drop the first space of the indentation when a
completion is decoded alone. \Cref{tab:placement} therefore cuts every completion at the first fence and restores the
dropped space\rev{, for every model; this changes seven of the eleven models and leaves LLaDA, iLLaDA, Qwen2.5 and Llama-3,
whose completions contain no fence, unchanged. All HumanEval scores in this paper are after this clean-up, and MBPP is
scored without it.} \rev{Before and after the clean-up, HumanEval pass@1 is \blOursHE{} and \blOursHEfence{} for \model{}, \blEdlmHE{} and \blEdlmHEfence{} for Efficient-DLM, \blNemoHE{} and \blNemoHEfence{} for Nemotron-Labs-Diffusion, \blDreamHE{} and \blDreamHEfence{} for Dream, \blSumiHE{} and \blSumiHEfence{} for Sumi, \blMistralHE{} and \blMistralHEfence{} for Mistral, and \blLlamaTwoHE{} and \blLlamaTwoHEfence{} for Llama-2.}

\paragraph{Reproduction checks.}
Run with its official code, LLaDA-8B-Base matches its published numbers within 0.53 points on MMLU, ARC-C,
HellaSwag, TruthfulQA, WinoGrande and PIQA; its flexible-extract GSM8K is lower (\rev{\blLladaGSM})
because its 1{,}024-token canvas keeps writing after the answer, while strict match\rev{, which we report,} matches the
paper (\blLladaGSMstrict{} vs.\ \blpLladaGSM). \rev{Llama-3-8B matches the numbers LLaDA's authors measured within 0.4 points on the likelihood tasks except PIQA ($-1.1$) and on HumanEval and MBPP; on GSM8K, MATH and BBH it is 1.1, 0.7 and 1.6 points lower under our protocol;} \rev{Under our protocol LLaDA-8B-Base is below its report on MATH (\blLladaMATHsub{} on our 503-problem subset vs.\ \blpLladaMATH), BBH (\blLladaBBHsub{} on 1{,}080 problems vs.\ \blpLladaBBH) and HumanEval (\blLladaHE{} vs.\ \blpLladaHE), and iLLaDA-8B-Base on MATH (\blIlladaMATHsub{} vs.\ \blpIlladaMATH); the subset is within 0.6 points of the full MATH set on the models we ran on both, so these gaps are not from the subset. \model{}'s MATH score (\blOursMATHsub{} on the same subset) is above both models' reported numbers.} iLLaDA matches
its MMLU exactly and its likelihood-scored ablation within 1.4 points, and Nemotron-Labs-Diffusion, Efficient-DLM and
Sumi are within 5 points of their reports except Nemotron-Labs-Diffusion's PIQA ($-6.0$) and Sumi's HellaSwag ($-7.3$,
on 300 questions).

\rev{\Cref{tab:paired} gives the difference to LLaDA-8B-Base on every benchmark of \cref{tab:placement} with its paired
standard error, computed from the per-question differences of the two models on the same questions; differences use
unrounded scores.}

\begin{table}[!htbp]
  \centering
  \small
  \caption{\rev{\textbf{Paired comparison with LLaDA-8B-Base} (\model{} minus LLaDA, points, \cref{tab:placement}
  protocol). SE: standard error of the mean per-question difference; $z$ = difference / SE. Nine of the ten leads exceed
  two standard errors and TruthfulQA is at the threshold; the MMLU deficit is significant and WinoGrande is within noise.}}
  \label{tab:paired}
  \begin{tabular}{l r r r r}
    \toprule
    Benchmark & Questions & Difference & SE & $z$ \\
    \midrule
    MMLU & \pnMMLU & \pdMMLU & \pseMMLU & \pzMMLU \\
    ARC-Challenge & \pnARCC & \pdARCC & \pseARCC & \pzARCC \\
    ARC-Easy & \pnARCE & \pdARCE & \pseARCE & \pzARCE \\
    HellaSwag & \pnHS & \pdHS & \pseHS & \pzHS \\
    WinoGrande & \pnWG & \pdWG & \pseWG & \pzWG \\
    PIQA & \pnPIQA & \pdPIQA & \psePIQA & \pzPIQA \\
    TruthfulQA & \pnTQA & \pdTQA & \pseTQA & \pzTQA \\
    GSM8K & \pnGSM & \pdGSM & \pseGSM & \pzGSM \\
    MATH (503) & \pnMATH & \pdMATH & \pseMATH & \pzMATH \\
    BBH (1{,}080) & \pnBBH & \pdBBH & \pseBBH & \pzBBH \\
    HumanEval & \pnHE & \pdHE & \pseHE & \pzHE \\
    MBPP & \pnMBPP & \pdMBPP & \pseMBPP & \pzMBPP \\
    \bottomrule
  \end{tabular}
\end{table}

\paragraph{\rev{Implementation checks.}}
\rev{The evaluation uses the same model code as training and matches the training forward pass within $3\times10^{-4}$ in
fp32; cached block generation produces the same tokens as uncached generation, and every task is scored on all of its
questions, except MATH and BBH, which use the fixed subsets above.}

\subsection{Instruction tuning and its evaluation}
\label{app:instructeval}

\paragraph{Data.} The supervised fine-tuning mixture has \inSFTSamples{} samples and \inSFTTokens{} tokens, drawn from
openly licensed post-training sets: instruction-following and chat data, math and code solutions (code rows kept only if
they pass their unit tests), STEM and science question answering, safety data, Tulu~3 and SmolTalk, and the training
splits of MMLU (auxiliary train), ARC, OpenBookQA and CommonsenseQA as concise multiple-choice questions. \rev{Long synthetic reasoning
traces are removed (responses keep short step-by-step solutions)} and samples longer than 4{,}096 tokens are dropped.

\paragraph{Recipe.} We start from the final pretrained checkpoint and train for 5{,}203 steps on 128 H100 GPUs with
the pretraining objective restricted to response tokens: the prompt stays clean, each response begins on a block
boundary, one end-of-turn token closes the response and the rest of its final block is filled with end-of-sequence
tokens, so the decoder stops after that block. Samples are packed into 8{,}192-token windows with attention masks and
Mamba sequence indices that keep packed conversations independent. Embeddings of the chat-template tokens, which are
untrained in the base model, are initialized from related tokens. \rev{We train for three epochs with a global batch of 128 sequences of 8{,}192 tokens, AdamW with learning rate $10^{-5}$, 50 warmup steps and a linear decay to $10^{-6}$ over the last 15\% of steps, weight decay 0.1 and clipping 1.0; 5\% of the loss tokens are replayed from the pretraining data.} Validation loss falls from 0.561 at the first
checkpoint to 0.539 at the last, with no skipped steps.

\paragraph{Evaluation.} \rev{Our protocol is} zero-shot generation with the chat template, block size 32 and confidence-ordered
decoding with one token per step\rev{; baseline exceptions are marked in \cref{tab:instruct}}. Multiple-choice answers are generated (up to 256 tokens; for MMLU-Pro the better of 256 and 512)
and parsed with the same answer extractor for both models; GSM8K, MATH-500, HumanEval and MBPP use 512 tokens and IFEval
1{,}024. For LLaDA-8B-Instruct we run three settings, its official generation settings, the best settings reported for
it, and ours, and report the best per benchmark. \rev{For HumanEval and MBPP we also search its decoding grid (answer length
256 or 512, blocks of 32 or one block, with and without zeroing the end-of-sequence confidence; MBPP with its reported
4-shot prompt) and report the best of these 8 settings for each benchmark, length 512 with blocks of 32 and zeroing on for both: \inLladaHE{}
and \inLladaMBPP, against 49.4 and 41.0 in its report.} \rev{iLLaDA-8B-Instruct is run with its authors' sampler, in our settings and in its recommended ones (generation
length and block 3/3 or 4/4 with 5 shots for MMLU, 2{,}048/32 for GSM8K, HumanEval, ARC-C and IFEval, 4{,}096/32 for MATH-500 and
MMLU-Pro, 2{,}048/16 for MBPP, with its end-of-reasoning boost), and we report the better per benchmark. Its long reasoning
is cut off in our settings (GSM8K 34.0), so its scores come from its own settings, except MBPP, where the same
8-setting grid as for LLaDA-8B-Instruct is best (4-shot, length 512, blocks of 32: \inIlMBPP). Decoding all of MMLU-Pro
with 4{,}096 tokens was too costly, so its MMLU-Pro score is on a random 1{,}000-question subset (fixed seed); with our
256- and 512-token budgets it scores 4.7 and 8.9 on the full set. On MT-Bench the judge's score could not be parsed for
7 of its 160 answers; they are excluded from its average (\inIlMTBzero{} if scored 0). Its answers end with a bold
``\textbf{Answer}: X'', which the extractor also accepts; this changes no prediction of the other two models. Its reported
scores are 71.6 (MMLU), 89.0 (GSM8K), 65.9 (HumanEval) and 58.0 (MBPP).} MT-Bench uses single-answer grading on a 1--10 scale over its 80 two-turn questions, with Qwen2.5-72B-Instruct as the
judge \rev{for all three models} (the judge's score could not be parsed for 2 of LLaDA-8B-Instruct's 160 answers); absolute
scores depend on the judge, so only the comparison between the two models is meaningful.

\section{Additional Analysis}
\label{app:analysis}

\subsection{Benchmarks through training}

\begin{figure}[!htbp]
  \centering
  \input{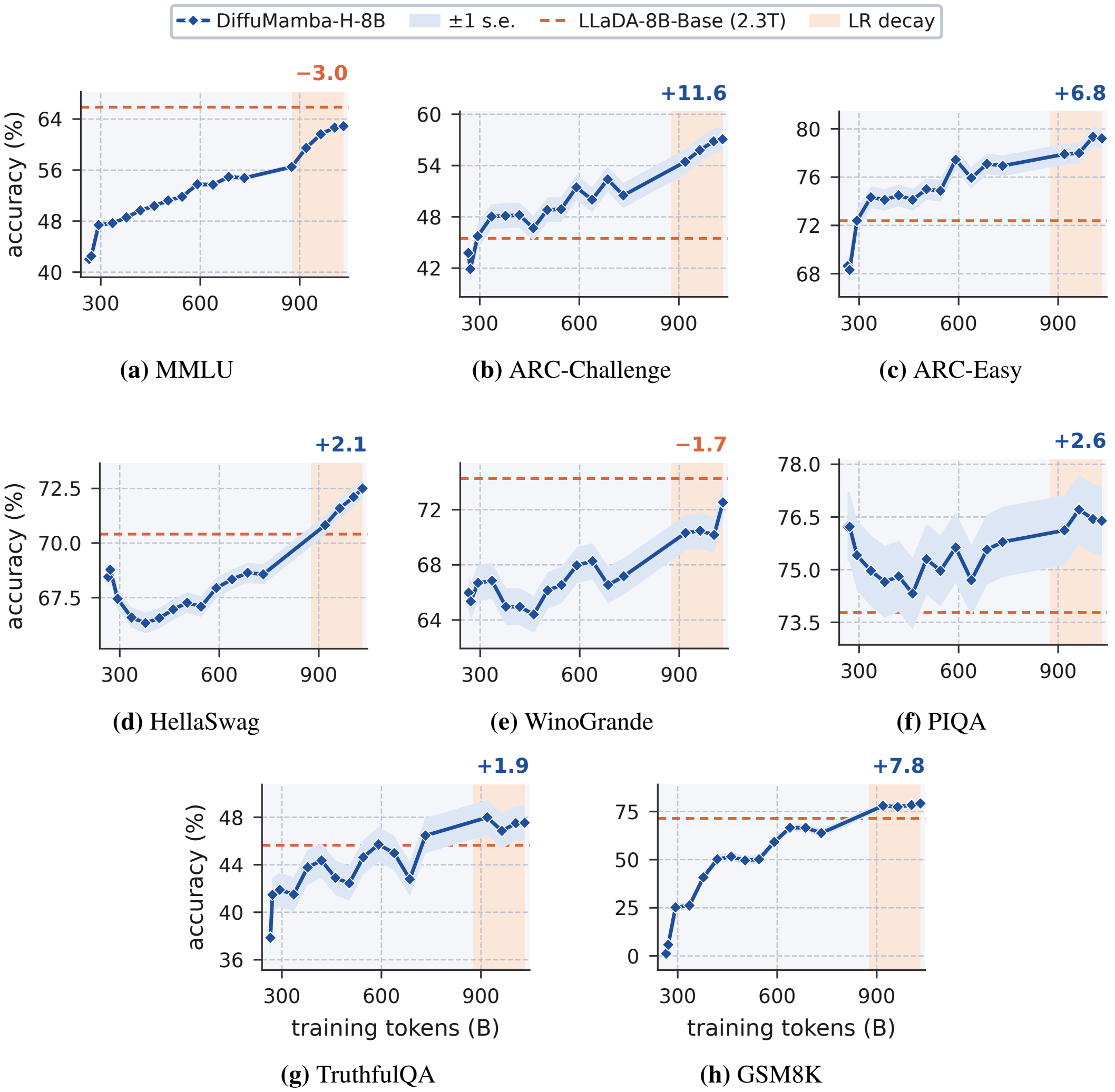}
  \caption{\textbf{Benchmark trajectories.} Every evaluated checkpoint against training tokens, with one-standard-error
  bands; dashed lines are LLaDA-8B-Base under our protocol, the shaded band is the decay, and the number on each panel
  is the final difference to LLaDA. \rev{GSM8K is scored on a 500-problem subset (5-shot, strict match), so its final difference ($+7.8$) differs from \cref{tab:placement} (all 1{,}319 problems, 4-shot: $+5.5$).} GSM8K improves the most over training, and several tasks move mainly in the decay: MMLU gains 6.4 points there and WinoGrande closes to within 1.7 points of LLaDA.}
  \label{fig:trajectory}
\end{figure}

We evaluated the suite every 10k steps \rev{from 70k to 170k} at constant learning rate and four times in the decay (\cref{fig:trajectory}).
\textbf{Math improves the most}: GSM8K \rev{(5-shot, 500-problem subset, strict match)} rose from \rev{1.2} at 265B tokens to \rev{50.2} at 419B and \rev{79.2} at the end, which we
attribute to the math and code data, about 30\% of all tokens. \textbf{The late phase lifts almost every task}: from step
170{,}000, 30k steps before the decay, to the end, MMLU rose from \aMMLU{} to \oursMMLU, ARC-Challenge from \aARCC{} to \oursARCC{} and WinoGrande
from \aWG{} to \oursWG; MMLU gained 6.4 points in the decay alone. \textbf{Some tasks move only late}: WinoGrande stayed between 64 and 68 from 70k to 170k steps and closed its gap
to LLaDA from 7.1 points at step 170{,}000 to 1.7 at the end, and HellaSwag crossed LLaDA only then. A log-linear fit to the
constant-learning-rate checkpoints projected MMLU \projMMLU{} at the end of the run; the final model reached \oursMMLU.
Judging a run before its decay therefore underestimates it.

\subsection{Where the MMLU gap lies}

\begin{table}[!htbp]
  \centering
  \small
  \caption{\small \textbf{MMLU by category} (5-shot accuracy, \%) through the decay, against LLaDA-8B-Base under the
  same protocol. Every category improves through the decay; STEM ends 1.6 points behind LLaDA and the humanities, 4.7 behind, remain the largest gap.}
  \label{tab:mmlu}
  \begin{tabular}{l cccccc}
    \toprule
    Category & 200{,}250 & 209{,}500 & 220{,}000 & 230{,}000 & \evalstep & LLaDA-8B-Base \\
    \midrule
    STEM            & \mmluStemA & \mmluStemB & \mmluStemC & \mmluStemD & \mmluStemE & \mmluStemL \\
    Humanities      & \mmluHumA  & \mmluHumB  & \mmluHumC  & \mmluHumD  & \mmluHumE  & \mmluHumL \\
    Social sciences & \mmluSocA  & \mmluSocB  & \mmluSocC  & \mmluSocD  & \mmluSocE  & \mmluSocL \\
    Other           & \mmluOthA  & \mmluOthB  & \mmluOthC  & \mmluOthD  & \mmluOthE  & \mmluOthL \\
    \midrule
    All             & \mmluTwoHundred & \bMMLU & \cMMLU & \zMMLU & \oursMMLU & \lMMLU \\
    \bottomrule
  \end{tabular}
\end{table}

\begin{figure}[!htbp]
  \centering
  \input{figures/fig7_mmlu_subjects_sub.tex}
  \caption{\textbf{MMLU by category and subject.} \textbf{(a)} Categories over training (dashed: LLaDA-8B-Base).
  \textbf{(b)} Categories at step 170{,}000, at the final step and for LLaDA. \textbf{(c)} The ten largest leads and gaps
  among 57 subjects at the final step; the other 37 lie between $-6.4$ and $+1.3$ points. \rev{The gap to LLaDA is broad rather than concentrated, and most single-subject differences are within about two standard errors.}}
  \label{fig:mmlu}
\end{figure}

MMLU is the task on which \model{} is furthest behind LLaDA (\cref{fig:mmlu,tab:mmlu}). Every category rose by 6.9 to
10.6 points from step 170{,}000 to the end. \rev{The gap is broad: every category ends behind LLaDA (humanities $-4.7$,
other $-2.8$, social sciences $-2.0$, STEM $-1.6$). By subject the picture is mixed: \model{} leads on 20 of 57, including
college mathematics ($+16.0$) and college computer science ($+11.0$), and trails most on global facts ($-15.0$), business
ethics ($-12.0$), elementary mathematics ($-10.1$) and moral scenarios ($-9.9$). A single-subject difference has a
standard error of about 7 points on the 100-question subjects and about 2 on the largest ones, so gaps of a few points
are noise; the elementary-mathematics and moral-scenarios gaps (378 and 895 questions, three and four standard errors)
are not. The simplest explanation is training volume: LLaDA saw \tokenRatio{} more
tokens, and our MMLU rose 6.4 points in the decay alone. That knowledge-rich data would close the gap is a hypothesis we
did not test.}

\subsection{Performance against training compute}

\begin{figure}[!htbp]
  \centering
  \input{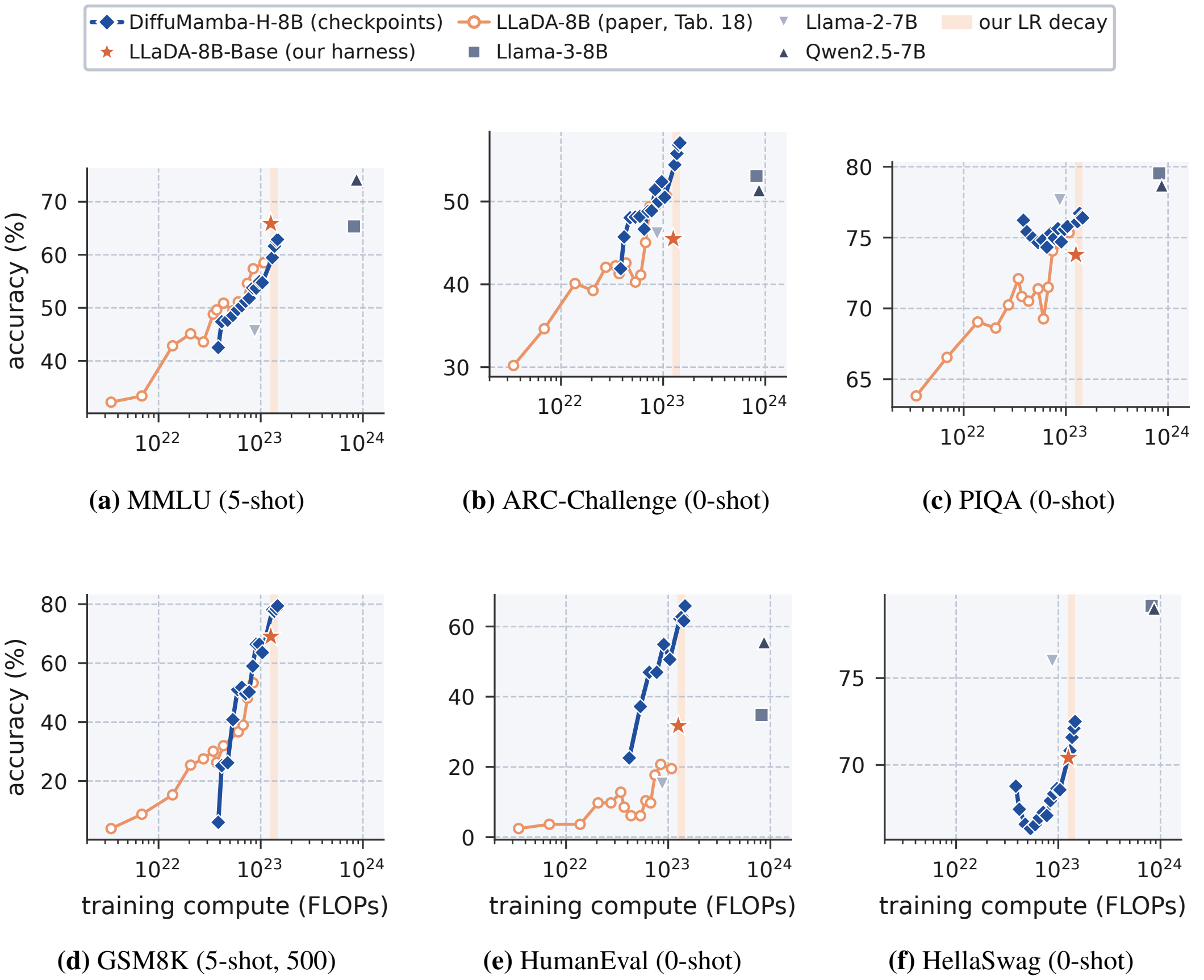}
  \caption{\textbf{Benchmarks against training compute} (in the style of LLaDA's Figure~3). Compute is analytic FLOPs
  per token times tokens: \flopsPerTok{} GFLOP for \model{} (clean stream and two noisy copies, \cref{app:hparams}),
  and $6N + 6Ln_{\mathrm{ctx}}d$ for single-stream models, with $N$ all parameters and $6Ln_{\mathrm{ctx}}d$ the
  attention-score matmuls at the training context \rev{for causal AR models and $12Ln_{\mathrm{ctx}}d$ for bidirectional LLaDA}
  (LLaDA \rev{54.6} GFLOP; Llama-3 8k context, Llama-2 and Qwen2.5 4k).
  \model{} checkpoints from step 64{,}750 to 236{,}341, with the learning-rate decay shaded. Stars: LLaDA-8B-Base in our
  harness; open circles: LLaDA's published intermediate checkpoints (its own harness); squares and triangles: AR models
  in our harness. GSM8K uses our 5-shot, 500-problem protocol, so AR models are not drawn there. \rev{HumanEval after the output clean-up of \cref{app:eval}, for every model.} At matched compute \model{} is level with LLaDA's intermediate checkpoints on ARC-C and PIQA, ahead on HumanEval and behind on MMLU.}
  \label{fig:bl-scaling}
\end{figure}

Our objective processes each token three times, so the full run used \totalFlops{} FLOPs against about
\rev{\blLladaFlopsActual}{} for LLaDA-8B-Base counted the same way, \rev{with its bidirectional attention scores counted in full (a ratio of \flopRatio)} (\cref{fig:bl-scaling}). At matched compute\rev{ (\blMatchOursFlops{} vs.\ \blMatchLladaFlops{} FLOPs)}, \model{} at
step 170{,}000\rev{, before its decay,} and LLaDA at 1.98T tokens are level on ARC-C (\blMatchOursARCC{} vs.\ \blMatchLladaARCC) and PIQA
(\blMatchOursPIQA{} vs.\ \blMatchLladaPIQA), ahead on HumanEval (\rev{\blMatchOursHE}{} vs.\ \blMatchLladaHE\rev{, after the clean-up, which leaves LLaDA unchanged}) and behind on
MMLU (\blMatchOursMMLU{} vs.\ \blMatchLladaMMLU). \rev{LLaDA's checkpoint comes after its learning-rate drop from $4\times10^{-4}$ to $10^{-4}$ at 1.2T tokens, which likely favours it here, most of all on MMLU.} LLaDA's intermediate numbers come from its own harness, so this
comparison is indicative.

\subsection{Decoding efficiency}
\label{sec:decoding}

\paragraph{Why a step is cheap.}
A denoising step of \model{} processes only the \blockSize{} positions of the current block: the \nAttn{} attention
layers read cached keys and values of the clean prefix (24\,KiB per token, $21\times$ less than a 32-layer model with
32 key--value heads) and the \nMamba{} Mamba-2 layers start from a cached fixed-size state. LLaDA re-encodes the prompt
and the whole answer at every step. The cache is exact by construction: training lets a noisy block see only itself and
the clean blocks before it, so a committed block's keys, values and Mamba state never change, and nothing after the
current block enters the computation. Approximate caches for full-attention models, such as Fast-dLLM's prefix and dual
caches~\citep{wu2026fastdllm} and dKV-Cache~\citep{ma2025dkv}, are therefore unnecessary; Fast-dLLM's confidence
threshold does apply, and we added it as an option that leaves the evaluated sampler unchanged when off.

\paragraph{Setup.}
\label{app:longctx}
One H100 80GB, bf16, PyTorch 2.8, CUDA 12.8, no custom serving engine. Every method receives the same 128-token
prompt and generates exactly $L$ tokens ($L$ from 1k to 128k, one token per step, end-of-sequence token disabled); decode time excludes
the prefill and is measured after a warm-up. Each length has a time cap (one hour at batch 1, 30 minutes at batch 2--8);
longer generations are reported as t/o and nothing is extrapolated. \model{}, LLaDA and LLaDA + Fast-dLLM v1 run with
CUDA graphs. Qwen2.5-7B and Llama-3-8B decode with a static cache in CUDA graphs and a grouped-query decode attention
that reads the cache once per step (1.9--2.4$\times$ the time to read weights and cache; same GSM8K verdict as the
default attention on 484 and 480 of 500 problems); Llama-3.1-8B was not accessible. Memory beyond weights in
\cref{fig:headline}b is the peak allocated memory minus the bf16 weights (16.4\,GiB measured for \model{}, checkpoint
sizes for the others). Lengths beyond a model's training context are systems measurements only. CUDA-graph decoding
reproduces eager decoding token for token on all 500 GSM8K prompts. \rev{\model{} writes each block's keys and values into a preallocated cache in place; this decoder produces the same tokens as the one used for the accuracy evaluations.}

\paragraph{GSM8K.}
\rev{Speed and accuracy: all 1{,}319 problems with the 4-shot prompts of \cref{tab:placement}, batch 1, for every model and setting}; throughput counts answer tokens before the stop
string. \rev{Accuracy is strict match; the one-token-per-step accuracies of \model{}, Qwen2.5-7B and Llama-3-8B are the runs of \cref{tab:placement} (evaluation harness, batch 16).} LLaDA and Fast-dLLM v1 use LLaDA's 256-token protocol with blocks of 32. Fixed $k$ commits $k$ tokens per step;
a confidence threshold $\tau$ commits every masked token above $\tau$ (\cref{tab:tau}).

\begin{table}[!htbp]
  \centering
  \scriptsize
  \setlength{\tabcolsep}{4.2pt}
  \caption{\textbf{Average decode speed} (tokens/s) after generating $L$ tokens from a 128-token prompt, by batch size
  (one token per step) and, at batch 1, with fixed $k$ tokens per step. t/o: over the time cap; OOM: out of memory.
  \model{} slows only from \lgDmOne{} to \lgDmOte{} tokens/s over 128k generated tokens at batch 1, LLaDA times out after 8k, and LLaDA + Fast-dLLM v1 runs out of memory from 32k; fixed $k$ multiplies speed almost $k$-fold.}
  \label{tab:lcgen}
  \begin{tabular}{l c rrrrrrrr}
    \toprule
    Decoder & Batch & 1k & 2k & 4k & 8k & 16k & 32k & 64k & 128k \\
    \midrule
    \model{} & 1 & \lgDmOne & \lgDmTwo & \lgDmFour & \lgDmEight & \lgDmSixteen & \lgDmTt & \lgDmSf & \lgDmOte \\
     & 2 & \rev{146.3} & \rev{146.2} & \rev{145.8} & \rev{145.1} & \rev{144.5} & \rev{143.9} & \rev{138.7} & \rev{t/o} \\
     & 4 & \rev{261.7} & \rev{261.1} & \rev{259.9} & \rev{257.3} & \rev{255.1} & \rev{248.3} & \rev{231.4} & \rev{t/o} \\
     & 8 & \rev{417.6} & \rev{414.4} & \rev{408.2} & \rev{398.3} & \rev{381.2} & \rev{345.2} & \rev{t/o} & \rev{t/o} \\
    \addlinespace[2pt]
    Qwen2.5-7B (AR) & 1 & 115.6 & 114.9 & 115.2 & 113.7 & 109.9 & 103.2 & 91.7 & 74.6 \\
     & 2 & 229.0 & 227.1 & 226.2 & 221.6 & 212.5 & 195.8 & 168.0 & 131.5 \\
     & 4 & 451.3 & 446.3 & 441.9 & 428.6 & 401.2 & 361.3 & 296.6 & 207.8 \\
     & 8 & 875.6 & 860.3 & 839.1 & 786.8 & 700.1 & 579.8 & 421.4 & OOM \\
    \addlinespace[2pt]
    Llama-3-8B (AR) & 1 & 108.5 & 108.2 & 108.0 & 105.9 & 101.5 & 93.4 & 81.6 & 64.2 \\
     & 2 & 212.8 & 210.7 & 208.6 & 202.5 & 189.9 & 170.2 & 141.6 & 102.6 \\
     & 4 & 415.3 & 408.5 & 399.0 & 376.7 & 337.4 & 281.6 & 211.1 & OOM \\
     & 8 & 792.0 & 772.4 & 732.9 & 658.2 & 552.7 & 424.5 & OOM & OOM \\
    \addlinespace[2pt]
    LLaDA + Fast-dLLM v1 & 1 & 62.8 & 49.5 & 35.0 & 21.6 & 8.8 & OOM & OOM & OOM \\
     & 2 & 80.1 & 67.5 & 42.8 & 16.6 & OOM & OOM & OOM & OOM \\
     & 4 & 116.1 & 83.0 & 34.4 & OOM & OOM & OOM & OOM & OOM \\
     & 8 & 145.2 & OOM & OOM & OOM & OOM & OOM & OOM & OOM \\
    \addlinespace[2pt]
    LLaDA-8B & 1 & 24.3 & 12.0 & 6.1 & 2.7 & t/o & t/o & t/o & t/o \\
     & 2 & 23.9 & 12.1 & 6.0 & t/o & t/o & t/o & t/o & t/o \\
     & 4 & 24.3 & 12.5 & t/o & t/o & t/o & t/o & t/o & t/o \\
     & 8 & 24.5 & 12.6 & t/o & t/o & t/o & t/o & t/o & t/o \\
    \addlinespace[2pt]
    \midrule
    \model{}, $k=2$ & 1 & \rev{152.2} & \rev{152.1} & \rev{151.8} & \rev{151.2} & \rev{150.3} & \rev{148.1} & \rev{147.0} & \rev{141.9} \\
    \model{}, $k=4$ & 1 & \rev{289.0} & \rev{288.8} & \rev{288.2} & \rev{287.1} & \rev{285.3} & \rev{281.3} & \rev{273.7} & \rev{266.0} \\
    \model{}, $k=8$ & 1 & \rev{531.8} & \rev{531.4} & \rev{530.1} & \rev{528.1} & \rev{524.3} & \rev{516.3} & \rev{501.8} & \rev{478.2} \\
    LLaDA + Fast-dLLM v1, $k=2$ & 1 & 100.6 & 90.0 & 59.2 & 34.3 & 12.0 & OOM & OOM & OOM \\
    LLaDA + Fast-dLLM v1, $k=4$ & 1 & 170.7 & 145.1 & 92.2 & 49.5 & 15.2 & OOM & OOM & OOM \\
    LLaDA + Fast-dLLM v1, $k=8$ & 1 & 242.3 & 216.6 & 127.6 & 63.9 & 15.4 & OOM & OOM & OOM \\
    LLaDA-8B, $k=2$ & 1 & 47.1 & 23.9 & 12.1 & 5.4 & t/o & t/o & t/o & t/o \\
    LLaDA-8B, $k=4$ & 1 & 92.4 & 47.7 & 24.2 & 10.7 & t/o & t/o & t/o & t/o \\
    LLaDA-8B, $k=8$ & 1 & 172.3 & 94.6 & 48.3 & 21.5 & 8.6 & t/o & t/o & t/o \\
    \bottomrule
  \end{tabular}
\end{table}

\begin{table}[!htbp]
  \centering
  \scriptsize
  \setlength{\tabcolsep}{4.2pt}
  \caption{\textbf{Windowed speed and peak memory along the generation}, batch 1: tokens/s over the 1{,}024 tokens
  ending at each position, and peak memory after $L$ generated tokens. --: no 1{,}024-token window before 2k, no
  per-position speed for LLaDA and LLaDA + Fast-dLLM v1 (they re-encode the whole sequence at every step), or no data past
  a time-out or out-of-memory. \model{}'s peak memory grows by \rev{3.3}\,GiB over 128k generated tokens, against 9\,GiB for Qwen2.5 and 18\,GiB for Llama-3.}
  \label{tab:lcgenwin}
  \begin{tabular}{l l rrrrrrrr}
    \toprule
    Decoder & & 1k & 2k & 4k & 8k & 16k & 32k & 64k & 128k \\
    \midrule
    \model{} & window tok/s & \rev{--} & \rev{78.1} & \rev{77.8} & \rev{77.3} & \rev{78.4} & \rev{77.7} & \rev{73.5} & \rev{67.7} \\
     & peak memory (GiB) & \rev{17} & \rev{17} & \rev{17} & \rev{17} & \rev{17} & \rev{18} & \rev{19} & \rev{20} \\
    Qwen2.5-7B (AR) & window tok/s & -- & 114.2 & 115.3 & 111.6 & 105.4 & 95.4 & 79.6 & 64.1 \\
     & peak memory (GiB) & 15 & 15 & 15 & 15 & 16 & 17 & 19 & 24 \\
    Llama-3-8B (AR) & window tok/s & -- & 107.9 & 107.5 & 103.3 & 96.2 & 84.4 & 70.7 & 53.3 \\
     & peak memory (GiB) & 16 & 16 & 16 & 17 & 18 & 20 & 25 & 34 \\
    LLaDA + Fast-dLLM v1 & window tok/s & -- & -- & -- & -- & -- & -- & -- & -- \\
     & peak memory (GiB) & 19 & 23 & 30 & 45 & 75 & OOM & OOM & OOM \\
    LLaDA-8B & window tok/s & -- & -- & -- & -- & -- & -- & -- & -- \\
     & peak memory (GiB) & 16 & 17 & 18 & 21 & t/o & t/o & t/o & t/o \\
    \bottomrule
  \end{tabular}
\end{table}

\begin{table}[!htbp]
  \centering
  \small
  \setlength{\tabcolsep}{5pt}
  \caption{\textbf{Parallel decoding of \model{} on GSM8K} (CUDA graphs, batch 1). $\tau$: confidence threshold (every
  masked token above $\tau$ is committed, and always the most confident one); $k$: fixed tokens per step. At $\tau=1$ the
  sampler is identical to $k=1$: same tokens on all 500 problems with graphs and on 50 eager. Speedup over LLaDA-8B
  (\lcGsmLlTps{} tokens/s). A threshold of 0.9 doubles tokens per step at unchanged accuracy, whereas fixed $k=2$ at the same speed loses \lcGsmDmKtwoDrop{} points against one token per step. \rev{All 1{,}319 problems; every row except $k=1$ is one timed run with the in-place decoder.}}
  \label{tab:tau}
  \begin{tabular}{l rrrrrr}
    \toprule
    Schedule & Flexible & Strict & Tokens/s & s / question & Tokens / step & Speedup \\
    \midrule
    $k=1$ (evaluated) & \rev{76.1} & \rev{75.8} & \lcGsmDmOneTps & \rev{1.82} & 1.00 & \lcGsmDmOneSpd$\times$ \\
    $\tau=0.95$ & \rev{76.5} & \rev{76.0} & \lcGsmDmTnfTps & \rev{1.13} & \lcGsmDmTnfTpf & \lcGsmDmTnfSpd$\times$ \\
    $\tau=0.9$ & \rev{76.0} & \rev{75.4} & \lcGsmDmTnTps & \rev{1.00} & \lcGsmDmTnTpf & \lcGsmDmTnSpd$\times$ \\
    $\tau=0.8$ & \rev{75.3} & \rev{74.8} & \lcGsmDmTeTps & \rev{0.86} & \lcGsmDmTeTpf & \lcGsmDmTeSpd$\times$ \\
    $\tau=0.7$ & \rev{75.0} & \rev{74.7} & \lcGsmDmTsTps & \rev{0.73} & \lcGsmDmTsTpf & \lcGsmDmTsSpd$\times$ \\
    $\tau=0.5$ & \rev{67.6} & \rev{67.2} & \lcGsmDmTfTps & \rev{0.56} & \lcGsmDmTfTpf & \lcGsmDmTfSpd$\times$ \\
    $k=2$ (fixed) & \rev{68.2} & \rev{67.7} & \lcGsmDmKtwoTps & \rev{1.00} & \lcGsmDmKtwoTpf & \lcGsmDmKtwoSpd$\times$ \\
    $k=4$ (fixed) & \rev{48.8} & \rev{47.1} & \lcGsmDmKfourTps & \rev{0.70} & \lcGsmDmKfourTpf & \lcGsmDmKfourSpd$\times$ \\
    $k=8$ (fixed) & \rev{16.1} & \rev{14.8} & \lcGsmDmKeightTps & \rev{1.24} & \lcGsmDmKeightTpf & \lcGsmDmKeightSpd$\times$ \\
    \bottomrule
  \end{tabular}
\end{table}

\begin{takeaway}
\takeawaytitle{Takeaway.} The exact block cache keeps \model{}'s speed falling only slowly as the generation grows (\lgDmOne{} to \lgDmOte{}
tokens/s from 1k to 128k at batch 1), while LLaDA and LLaDA + Fast-dLLM slow down and time out or run out of memory
early. Fixed multi-token schedules cost accuracy; a confidence threshold of 0.9 doubles tokens per step at unchanged
GSM8K accuracy.
\end{takeaway}

\needspace{8\baselineskip}\origappsubsection{Order of unmasking}

\begin{figure}[!htbp]
  \centering
  \input{figures/fig14_bl_genviz_sub.tex}
  \caption{\textbf{Order of unmasking.} One answer of \model{} (4-shot GSM8K prompt, greedy, blocks of 32; the first
  block also holds the end of the prompt). Each token is shaded by the forward pass of its block at which it was committed,
  from first (pale) to last (dark). (a) One token per forward pass, the evaluated protocol. (b) Confidence-threshold
  decoding: each pass commits every masked position whose confidence is at least 0.9. The answer (18) is correct in both. Tokens are committed mostly left to right within a block, and the threshold sampler writes the same answer in \blVizBPassesThr{} instead of \blVizBPasses{} forward passes.}
  \label{fig:bl-genviz}
\end{figure}

\Cref{fig:bl-genviz} shades every token of one GSM8K answer by the forward pass of its block at which it was committed.
Within a block the order is mostly left to right (85\% and 89\% of token pairs in reading order over the two answers we
inspected), with informative exceptions: a result is sometimes committed before the arithmetic that produces it, such
as the 9 of ``16 $-$ 3 $-$ 4 $=$ 9''. With a confidence threshold the same answer is produced token for token in
\blVizBPassesThr{} forward passes instead of \blVizBPasses{}, because predictable spans are committed together.

\subsection{Mixer comparison at 3B}
\label{app:mixer3b}

\begin{table}[!htbp]
  \centering
  \small
  \setlength{\tabcolsep}{4pt}
  \caption{\textbf{Attention, hybrid and Mamba block-diffusion models at 3B}~\citep{singh2026fixedstate}: same data
  (300B Nemotron-CC tokens), size (28 layers, width 2{,}560), block size 32 and recipe, differing only in the mixer;
  the hybrid has 5 attention and 23 Mamba-2 layers. Downstream: zero-shot likelihood accuracy (\%) on eight
  common-sense and reasoning tasks (PQ PIQA, AC ARC-Challenge, HS HellaSwag, OB OpenBookQA, BQ BoolQ, SQ SciQ, CQ
  CommonsenseQA, IQ Social IQa). Decoding: batch 1, one H100, CUDA graphs, at a 256k-token context. The hybrid
  matches attention on validation loss and downstream accuracy while using a quarter of its memory and \rev{taking under half the time per decoding step} at long context; pure Mamba is fastest but loses about one point.}
  \label{tab:mixer3b}
  \begin{tabular}{l c ccccccccc cc}
    \toprule
    & & \multicolumn{9}{c}{Downstream accuracy} & \multicolumn{2}{c}{Decoding at 256k} \\
    \cmidrule(lr){3-11}\cmidrule(lr){12-13}
    Mixer & Val.\ NLL & PQ & AC & HS & OB & BQ & SQ & CQ & IQ & Avg. & ms/step & GB \\
    \midrule
    Attention & 1.104 & 65.5 & 22.6 & \textbf{34.7} & 21.0 & 61.6 & \textbf{82.9} & 18.8 & \textbf{40.0} & \textbf{43.4} & 29.3 & 81.9 \\
    \rowcolor{oursrow}
    Hybrid & \textbf{1.102} & \textbf{66.3} & 22.4 & 33.9 & \textbf{21.4} & \textbf{62.1} & 81.5 & 18.7 & 39.2 & 43.2 & 10.7 & 21.5 \\
    Mamba & 1.134 & 65.8 & \textbf{23.0} & 33.4 & 19.4 & 58.1 & 77.8 & \textbf{19.8} & 39.2 & 42.1 & \textbf{6.8} & \textbf{7.7} \\
    \bottomrule
  \end{tabular}
\end{table}

These models come from \rev{a controlled study by \citet{singh2026fixedstate}}, which motivated the hybrid design of
\model{}. At 3B and 300B tokens, the hybrid matches attention in validation loss (1.102 vs.\ 1.104 nats) and average
accuracy (43.2 vs.\ 43.4), while pure Mamba trails by about a point (\cref{tab:mixer3b}). At a 256k-token context the
hybrid's decoding step is $2.7\times$ faster than attention's and needs a quarter of the memory; pure Mamba is flat in
the context length but pays in quality. The hybrid layout of \model{} keeps this balance at 8B.

\section{Limitations}
\label{sec:limitations}
Our instruction-tuned model uses supervised fine-tuning only, without preference optimization or reinforcement
learning. Our base-model like-for-like
comparison is with LLaDA-8B-Base on twelve English benchmarks, with \rev{MATH and BBH} on fixed subsets and
single-seed scores. The other models in \cref{tab:placement} are evaluated in our harness, but each with its own
sampler\rev{ (and, for Dream and Sumi, its own likelihood estimator)} (\cref{app:baselines}), and code scores of a few hundred problems are noisy. The objective, hybrid layout and data mix were not ablated at 8B, so
we do not claim that each component is individually necessary. \rev{The comparison with LLaDA-8B-Base changes data
(\dMath{} math, \dCode{} code and \dStem{} STEM tokens, including instruction-format sets), objective, context length
(\seqLen{} vs.\ 4{,}096 tokens) and size (\nParams{} vs.\ 8.0B parameters) at once, so it does not isolate the effect of any
one of them.} The mix contains synthetic question--answer, STEM
and code instruction data and synthetic reasoning traces. Our objective costs
about 2.7 times the FLOPs per token of a single-stream model, so \model{} is more token-efficient than LLaDA-8B-Base
but used about \rev{\flopRatio{} its training FLOPs, counted the same way}. \rev{We did not compare our objective with a single
noisy copy at matched FLOPs, so part of the token efficiency may come from the extra compute per token.} Finally, the spike guard and learning-rate reductions
were adopted in response to bursts rather than designed in advance.

\FloatBarrier

\end{document}